\documentclass{article}

\usepackage[T1]{fontenc}
\usepackage[preprint]{icml2026}
\usepackage{amsmath}
\usepackage{amssymb}
\usepackage{amsthm}
\newtheorem{theorem}{Theorem}[section]
\newtheorem{proposition}[theorem]{Proposition}
\newtheorem{corollary}[theorem]{Corollary}
\theoremstyle{definition}

\theoremstyle{remark}
\newtheorem{remark}[theorem]{Remark}
\usepackage{array}
\usepackage{booktabs}
\usepackage{graphicx}
\usepackage{listings}
\usepackage{newunicodechar}
\usepackage{xcolor}
\usepackage{placeins}
\usepackage[hidelinks]{hyperref}
\usepackage{xurl}

\newunicodechar{∈}{\ensuremath{\in}}
\newunicodechar{≤}{\ensuremath{\leq}}

\graphicspath{{figures-and-tables/}{figures-and-tables/}}

\newcommand{\nki}{NKI}
\newcommand{\verus}{Verus}
\newcommand{\trainium}{Trainium}
\newcommand{\opus}{Opus 4.6}
\newcommand{\haiku}{Haiku 4.5}
\newcommand{\glm}{GLM 5.3 Flash}

\newcolumntype{L}[1]{>{\raggedright\arraybackslash}p{#1}}

\icmltitlerunning{Agent Memory Scaling Laws}

\begin{document}
\twocolumn[
  \icmltitle{Agent Memory Scaling Laws for Verified Trainium Kernel Generation}
  \icmlsetsymbol{intern}{*}
  \begin{icmlauthorlist}
    \icmlauthor{Simran Kaur}{aws,princeton,intern}
    \icmlauthor{Evan Becker}{aws}
    \icmlauthor{Benjamin Bowman}{aws}
    \icmlauthor{Aditya Golatkar}{aws}
    \icmlauthor{Alessandro Achille}{aws}
    \icmlauthor{Wei Xia}{aws}
    \icmlauthor{Stefano Soatto}{aws}
  \end{icmlauthorlist}
  \icmlaffiliation{aws}{AWS Agentic AI}
  \icmlaffiliation{princeton}{Princeton University}
  \icmlcorrespondingauthor{Evan Becker}{evbecker@amazon.com}
  \vskip 0.3in
]
\printAffiliationsAndNotice{\textsuperscript{*}Work done during an internship at AWS Agentic AI. }

\begin{abstract}
Coding agents, while powerful, exhibit the tendency to produce voluminous code artifacts that lead to a lack of trust and reliability.  Formal verification methods mitigate this by enforcing that the agent's code satisfy a set of predetermined ``contracts'', where the code must pass a proof-of-correctness check to be admissible.  In the limit, any language model with full support will produce a verified solution given unbounded time. Thus, \textit{time-to-solution} is the principal metric that distinguishes the quality of agents in the verified setting.
We study how this search cost, measured
in output tokens, scales with the size of an in-context curriculum and depends
on its composition. Our testbed is iterative Trainium kernel generation, using
a formal verifier on Rust representations and fixed acceptance checks. Across
held-out targets, task-relevant curricula exhibit an approximate power law
between curriculum size and log-speedup over the measured range, and outperform
generic verified code. According to the theory of stochastic dynamical systems, the power-law exponent provides an empirical estimate of the growth rate of algorithmic mutual information between curriculum and target task as the curriculum grows.  Curated curricula reach about a \(2.9\times\)
output-token speedup over no curriculum; the lowest measured solve cost is
\(52\%\) lower, including curriculum prefill. To select examples before running
the search, we evaluate a score based on how they change the likelihood of the
unfinished target program, which strongly predicts downstream speedup.
Curriculum also improves solve rates for weaker
agents and yields faster executable kernels at a fixed search budget.
\end{abstract}

\section{Introduction}
\label{sec:intro}

Formally verifiable code generation, in which an agent writes both an
executable program and a machine-checkable proof of its behavior, offers a scalable way to extend human oversight and improve
long-term code maintainability~\citep{bursuc2025vericoding,ye2026vero}.
In this new paradigm, however, classical scaling laws for language models~\citep{kaplan2020scaling,hoffmann2022training, hestness2017deep} are insufficient predictors of efficacy. These laws predict held-out cross-entropy loss, yet with a verifier in the loop even a weaker agent with high loss can eventually reach a correct solution. What distinguishes agents is \emph{the time to a correct solution}, and how it varies with the resources available to them~\citep{levin1973universal,solomonoff1984optimum}.

\begin{figure*}[!t]
\centering
\includegraphics[width=\linewidth]{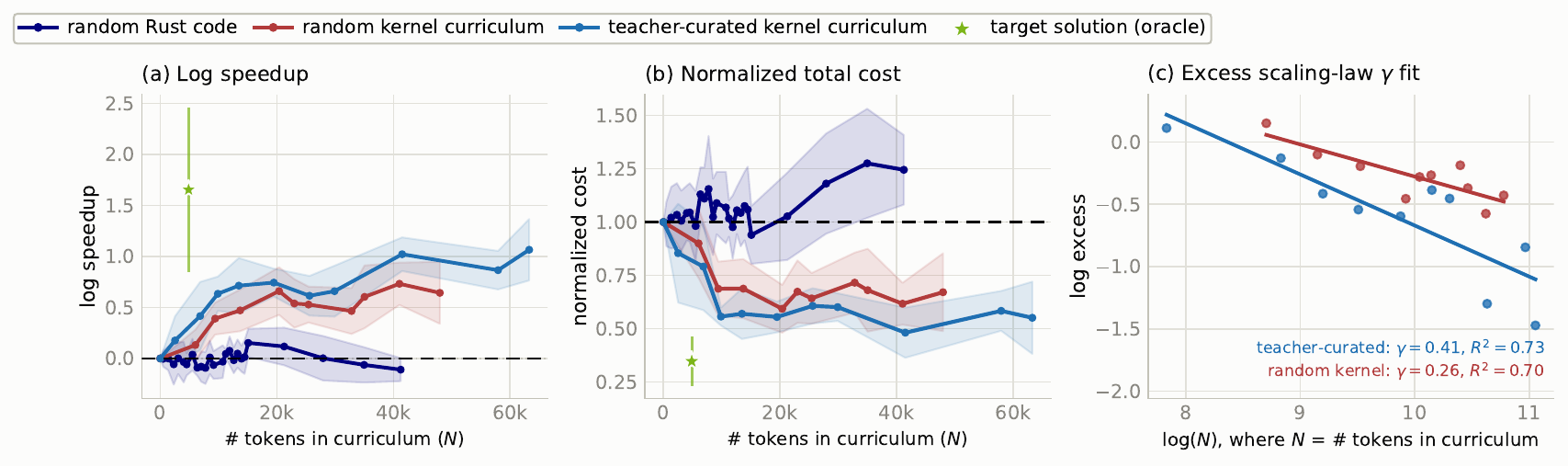}
\caption{\textbf{Task-relevant curricula speed up verified kernel generation as
the predicted power law (\opus{}).}
\textit{(a)} Log speedup \(\log S(N)\) versus curriculum size \(N\). Context with little algorithmic structure (random Rust
code) stays near the no-curriculum baseline (dashed line), while kernel curricula improve it with more examples; shaded bands show \(\pm 1\)
standard deviation across targets, and the star marks an oracle receiving the target solution in-memory.
\textit{(b)} Total USD cost, including curriculum prefill, relative to no
curriculum; values below \(1\) are cheaper, and the minimum marks the
cost-optimal curriculum size.
\textit{(c)} Log excess \(\log(\log S_\infty - \log S(N))\) versus \(\log N\).
The fitted slope is \(-\gamma\), so steeper lines approach the maximum speedup
faster.}
\label{fig:opus-timeopt-speedup-cost}
\end{figure*}

We study this scaling question in verified hardware kernel generation. For most
coding tasks, it is impossible to rule out that benchmark solutions appear in a
model's training data; a clean test instead requires a task with a precise date
before which no relevant data existed. Kernels for new hardware provide a natural
choice, therefore we use those for recent Trainium accelerators~\citep{nki-docs}.

In this setting, we measure how the cost of reaching a verified solution changes
as the agent is given more task-relevant context. Let \(T(N)\) be the number of
output tokens to the first accepted solution with \(N\) tokens of context,
which we use as a proxy for search time, \(T_0\) the baseline without it, and \(S(N) := T_0/T(N)\) the speedup. We find
that the log speedup approaches its maximum as a power law,
\[
\log S(N) \;\approx\; \log S_\infty - c\,N^{-\gamma},
\qquad 0<\gamma<1,
\]
providing empirical evidence for the time-to-solve theory
of~\citet{achille-soatto-universal-task-solvers}. This theory ties the speedup to the ideal algorithmic information the context
shares with the solution, which is not guaranteed to be accessible to the agent,
especially for longer contexts. However, over the range we test (up to about
\(60\)k context tokens), ideal and accessible information agree closely enough
for the law to describe our measurements well
(Appendices~\ref{app:theory} and~\ref{app:truncated-sampling}).

Naturally, we then ask how best to construct this context so as to improve the
scaling. We propose a \emph{curriculum}-based approach: before the agent attempts
a task, a selection strategy chooses which examples and other information to
supply in its context, without updating model weights. We find that the selection
strategy changes the parameters of this law: teacher-curated curricula achieve a
larger \(\gamma\) than randomly selected ones, giving a principled way to compare
curricula and choose what information is worth putting in memory.

These observations suggest optimizing the curriculum directly. We introduce
\emph{spec lift}, an offline score that measures how much a candidate curriculum
raises a reference model's likelihood of the target specification, and is
strongly correlated with downstream speedup. Selecting curricula greedily by spec
lift outperforms random selection at every budget, while LLM-based teacher
curation achieves about a \(2.9\times\) output-token speedup and \(52\%\) lower
solve cost.

Our contributions are as follows.
\begin{itemize}
  \item \textbf{We build a controlled setting for studying curricula in
  novel hardware kernel generation.} 
  Agents generate Trainium kernels in Rust and prove them correct against fixed
  specifications with \verus{}, a verifier for Rust programs~\citep{verus}.
  Because this hardware is new, little relevant data predates it, so speedups on
  held-out targets can be attributed to the verified curriculum kernels we supply
  (Sections~\ref{sec:experimental-setup} and~\ref{sec:qualitative-acceptance}). The Rust representation mirrors the
  \nki{} DSL, allowing for transpilation of accepted solutions back to
  executable kernels for timing
  (Section~\ref{sec:verified-kernel-generation}).

  \item \textbf{Curricula give predictable, composition-dependent speedups.}
  Across four held-out targets, time to a verified solution follows the
  predicted power law in curriculum size, and task-relevant kernel curricula
  improve it while generic verified code barely helps. Teacher-curated curricula
  achieve a larger \(\gamma\) than randomly selected ones, reaching about a
  \(2.9\times\) output-token speedup and \(52\%\) lower solve cost, including
  prefill (Sections~\ref{sec:results-speedups}
  and~\ref{sec:results-cost-weaker-agents}).

  \item \textbf{Spec lift selects useful curricula offline.}
  Spec lift, the increase in a reference model's likelihood of the target
  specification given a candidate curriculum, strongly predicts downstream
  speedup (\(r=0.95\)) before the agent attempts the task. Curricula built
  greedily from it outperform random selection at every budget
  (Section~\ref{sec:results-likelihood-lift}).

  \item 
  \textbf{Curricula also improve side-properties like kernel performance.}
  For a fixed 
  budget, curriculum reaches faster
  transpiled \nki{} kernels until the target-specific runtime saturates. We
  observe this with both the timing simulator and measured \nki{} latency
  (Section~\ref{sec:results-hardware-frontiers}). Curriculum is especially
  important for weaker agents, which often fail to reach any accepted solution
  without task-relevant examples (Section~\ref{sec:results-cost-weaker-agents}).
\end{itemize}

\section{Experimental Setup}
\label{sec:experimental-setup}

\subsection{Verified kernel generation agent}
\label{sec:verified-kernel-generation}

Our benchmark tasks are Trainium kernels written in Rust, so that their correctness can be
checked with \verus{}, a verifier for Rust programs~\citep{verus}. A fixed Rust
library mirrors the parts of the Neuron Kernel Interface (\nki{}), Trainium's
kernel programming language~\citep{nki-docs}, that our tasks need; its primitive
operations each have a stated effect that proofs can assume. For each target task, the agent receives
an unimplemented kernel function together with a specification of what it must
compute, which it cannot modify. It must write the kernel body and the proof
annotations \verus{} needs to show that the implementation meets this
specification. These proofs establish correctness of the Rust model, not of
floating-point execution on hardware.

We run this search with AutoHelix\footnote{\href{https://github.com/awslabs/AutoHelix}{https://github.com/awslabs/AutoHelix}}~\citep{autohelix2026}, a looped research agent
that repeatedly proposes a candidate kernel, checks it, and keeps notes across
iterations (Appendix~\ref{app:seed-project-layout}, Figure~\ref{fig:autohelix-loop}). A candidate is accepted only if
\verus{} proves it correct and it passes the additional checks described in
Section~\ref{sec:qualitative-acceptance}. Unlike kernel benchmarks that accept
candidates by passing test cases~\citep{kernelbench-verified,correctness-illusion,atrex-bench},
this gives an objective acceptance criterion. Because the Rust library mirrors
\nki{}'s structure, accepted kernels transpile to executable \nki{} kernels,
whose runtime we measure with a simulator or on hardware
(Appendix~\ref{app:verified-kernels}).

\subsection{Curriculum experiments}

We evaluate to what extent curriculum memory reduces the search cost of verified
kernel generation. Each task has fixed input (and additional optional input):

\begin{itemize}
    \item The task input \(X\) consists of the Rust library described above and
    the target specification: the unimplemented kernel function and the
    contract it must satisfy.

    \item The curriculum \(C\) is optional context
    supplied before the agent attempts the task, such as example kernels, proof
    patterns, or notes. In all reported experiments, \(C\) is fixed before the
    agent begins the target task. Adaptive curricula that add examples during
    the solve attempt are left to future work.
    The no-curriculum baseline
    uses \(C=\emptyset\). We measure curriculum size \(N\) as the total number
    of tokens across all files in the supplied curriculum folder.

    \item In solving the task, the agent produces a trajectory
    \(h \sim p(\cdot \mid X,C)\). We study how changing \(C\) reduces the number
    of generated output tokens before the first accepted solution.
\end{itemize}

See Appendix~\ref{app:seed-project-layout} for an example of the initial project state supplied to the agent, and
appendix~\ref{app:train-kernel-examples}
for
representative curriculum files.

\paragraph{Agent parameters.}
Unless otherwise noted, experiments use \opus{} with high reasoning effort; we
additionally report results for \haiku{} (model identifiers in
Appendix~\ref{app:agent-models}).
For each target and curriculum condition, we collect \(n=10\) independent
trajectories, each with a budget of two iterations of the agent loop.
An iteration is a full tool-using attempt rather than a single model call: the
agent may make many model calls, edit code, and run tests and verification
before submitting a candidate.
The verifier and acceptance checks are held fixed across curriculum conditions;
Appendices~\ref{app:judge-rubric} and~\ref{app:llm-judge-prompt} give the full
rubric and judge prompt.

\paragraph{Curricula.}
Curricula can be constructed from the following set of 18 train kernels:
\texttt{add}, \texttt{add\_relu}, \texttt{argmax}, \texttt{avgpool2d},
\texttt{bmm}, \texttt{conv2d}, \texttt{conv3d}, \texttt{cumsum},
\texttt{gelu}, \texttt{gemm}, \texttt{linear}, \texttt{log\_softmax},
\texttt{maxpool2d}, \texttt{rmsnorm}, 
\texttt{scaled\_dot\_product\_attention}, \texttt{softmax}, \texttt{sub}, and
\texttt{sum}. We evaluate on the following held-out target kernels:
\texttt{layernorm}, \texttt{max}, \texttt{batchnorm2d}, and
\texttt{depthwise\_conv}. 

Curriculum conditions differ in how the optional context \(C\) is selected.
Ordinary curriculum 
types
draw from the train-kernel set and grow as cumulative
ladders, usually from \(0\) to \(10\) examples. A curriculum type \(a\)
specifies a rule for selecting examples, and rung \(k\) specifies how many
examples from that rule are supplied. We write \(C_{a,k}\) for the curriculum
from type \(a\) at rung \(k\), and \(N_{a,k}\) for its token size. Here,
curriculum ``ordering'' means the rule by which the ladder grows as \(k\)
increases, not the within-prompt order of examples at a fixed rung.
Table~\ref{tab:curriculum-summary} summarizes several curriculum types.
Appendices~\ref{app:experiment-details}
and~\ref{app:additional-curriculum-results} give the exact ladders, additional
curriculum types and ablations, additional curriculum plots, and
contrast-derived memory construction.

\begin{table}[t]
\centering
\caption{\textbf{Different curriculum types.}
These conditions compare no memory, task-relevant kernel curricula, and generic
verified context. Appendix~\ref{app:additional-curriculum-results} includes
additional curriculum types and ablations.}
\label{tab:curriculum-summary}
\small
\begin{tabular}{p{0.32\linewidth}p{0.58\linewidth}}
\toprule
Curriculum & Description \\
\midrule
\texttt{No curriculum} &
No examples or memories are provided; the agent receives only the fixed task
input \(X\). \\
\texttt{Random kernel curriculum} &
Seeded random draws from the 18 train kernels; size-matched baseline for
curriculum effects. \\
\texttt{Teacher-curated kernel curriculum} &
Subset of the 18 train kernels selected and ordered by an LLM-based curation procedure (see Appendix~\ref{app:teacher-curated-construction} for details.) \\
\texttt{Random Rust code} &
Unrelated verified Rust/\verus{} snippets; tests whether gains come from
generic proof context rather than task-relevant kernels. \\
\bottomrule
\end{tabular}
\end{table}

\paragraph{Measuring \(T(N)\).}
For a curriculum \(C_{a,k}\) of size \(N_{a,k}\), we write
\(T(N_{a,k})\) for the number of generated output tokens in the
transcript prefix ending at the first accepted solution. This
includes reasoning/thinking tokens and model-generated tokens used for tool
calls\footnote{The token counter reads each transcript's
\texttt{modelUsage} block, so these counts include every model used in the
iteration, including sidecar model calls when present. Separate fields track
total tokens and cost, including input, cache creation, and cache reads.}.
If the first iteration is accepted, this count includes only that
iteration. If the first iteration is rejected and the second is accepted, the
count includes both iterations. Non-terminating trajectories are retained by
replacing their output-token count with an expected output-token estimate;
Appendix~\ref{app:output-token-accounting} describes this calculation.

We now describe how log speedup metrics are aggregated across the target tasks. For
target task \(j\), let \(\bar T_{0,j}\) and
\(\bar T_j(N_{a,k})\) be the average time-to-solve over the
\(n=10\) trajectories for the no-curriculum condition and curriculum
\(C_{a,k}\), respectively. For a particular curriculum \(C_{a,k}\), we compute
the log speedup separately for each of the four held-out targets
\(\mathcal{J}=\{\texttt{layernorm}, \texttt{max}, \texttt{batchnorm2d},
\texttt{depthwise\_conv}\}\) and then average across targets.\footnote{Each
target-level mean is computed over the \(n=10\) trajectories for that target
and curriculum condition. Computing the log speedup separately for each target
before averaging gives each target equal weight in log space. Averaging raw
output-token counts directly would overweight harder targets that require more
tokens to reach an accepted solution.}
\[
    \frac{1}{|\mathcal{J}|}
    \sum_{j \in \mathcal{J}}
    \log\left(
        \frac{\bar T_{0,j}}
        {\bar T_j(N_{a,k})}
    \right).
\]
The scaling law introduced in Section~\ref{sec:intro} predicts
\[
    \frac{1}{|\mathcal{J}|}
    \sum_{j \in \mathcal{J}}
    \left[
        \log\frac{\bar T_{0,j}}{T_{\infty,j}}
        -
        \log\frac{\bar T_{0,j}}
        {\bar T_j(N_{a,k})}
    \right]
    \approx cN_{a,k}^{-\gamma}.
\]
Motivated by the observed plateau in log speedup, we estimate \(T_{\infty,j}\)
as the smaller of the reference from all 18 training kernels and
\(\min_{a,k}\bar T_j(N_{a,k})\) over all curricula considered
for target \(j\).

\section{Results}
\label{sec:results}

\begin{figure}[!htbp]
\centering
\includegraphics[width=\linewidth]{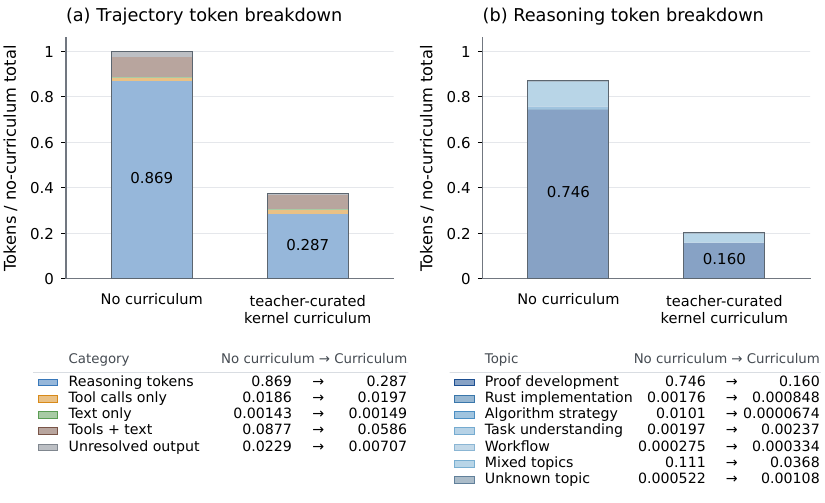}
\caption{\textbf{Output-token savings are concentrated in reasoning.}
\textit{(a)} Output-token categories for no curriculum and teacher-curated
curriculum.
\textit{(b)} Reasoning tokens attributed to the dominant topic of each
response, estimated from three randomly selected trajectories per target and
condition (12 trajectories per bar).
Both panels divide each target's category mean by that target's
no-curriculum mean total output before averaging the four ratios.
Bars show point estimates; numbers inside the bars label the largest
segment, and the legends give all category values to three significant digits.
The topic estimates use a subset of the trajectories, so their sums need
not equal the reasoning segment in panel~(a).
The teacher-curated condition is the fixed largest-size endpoint.}
\label{fig:token-breakdown}
\end{figure}

\begin{figure*}[!t]
\centering
\includegraphics[width=\linewidth]{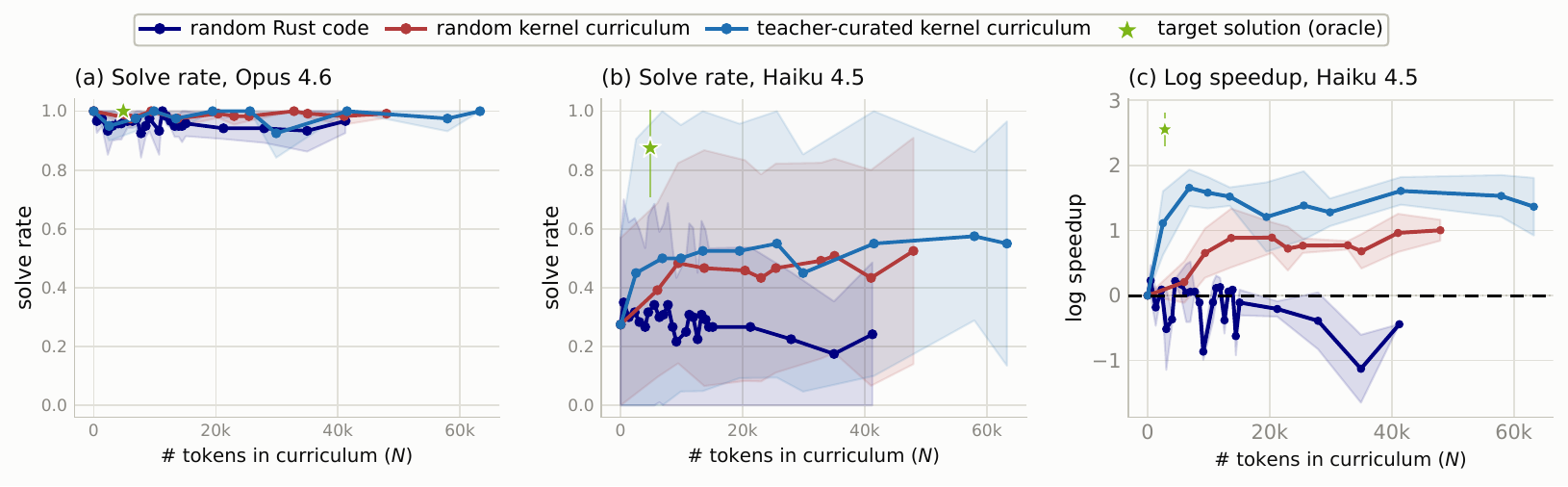}
\caption{\textbf{Curriculum helps weaker agents solve within budget.}
\textit{(a)} Aggregate solve rate for \opus{}, which is near ceiling, so
curriculum mainly changes efficiency. \textit{(b)} Aggregate solve rate for
\haiku{} across all four targets, which is much lower without curriculum; generic
random Rust context does not recover this gap, while kernel curricula increase
the fraction of trajectories that reach an accepted verified solution.
\textit{(c)} \haiku{} log speedup \(\log S(N)\) on the two targets where it
solves without curriculum (\texttt{max}, \texttt{batchnorm2d}); it rises within a
few examples and then plateaus. Shaded bands show \(\pm 1\) standard deviation
across targets.}
\label{fig:solve-rate-opus-haiku}
\end{figure*}

\subsection{Inference-time curriculum gives predictable speedups in time-to-solve}
\label{sec:results-speedups}

Using our time-to-solve metric, we first examine which contexts make for useful agentic memory.
Figures~\ref{fig:opus-timeopt-speedup-cost} and \ref{fig:haiku-speedup-cost} (for \opus{} and \haiku{}, respectively) show that composition, not just curriculum length, matters:
task-domain kernel curricula produce larger mean log-speedups than generic
verified Rust context, and the teacher-curated ordering gives the largest
observed gains.
Appendix~\ref{app:opus-standard-controls-ablations} reports additional \opus{}
controls and ablations. 

The random Rust code curriculum controls for length and syntactic information: it adds
verified Rust files, but little kernel-specific algorithmic or proof structure.
Random kernel curricula and teacher-curated kernel curricula instead supply
examples from the same kernel domain,
using different rules for selecting and ordering content.
These examples can narrow the agent's
search by showing relevant operation patterns, proof structure, and
implementation choices. The kernel curricula reduce time-to-solve as curriculum
size grows, with the teacher-curated ladder giving the strongest gains. For \opus{}, the
best teacher-curated point shown reaches mean log speedup slightly above \(1\),
corresponding to about a \(2.9\times\) output-token speedup over no curriculum
across the four held-out targets. The
target-solution (oracle) marker supplies a verified implementation of the target
task itself as context, and is included as an upper-bound diagnostic. 

Consistent with curriculum making the solution more likely rather than easier to write, most output-token savings for \opus{} come from reduced reasoning (Figure~\ref{fig:token-breakdown}). Preliminary
analysis associates most of the sampled reasoning savings with proof
development (Appendix~\ref{app:token-breakdown}).

\textbf{Scaling-law fits estimate effective \(\gamma\).}
The mean-log-speedup curves in Figure~\ref{fig:opus-timeopt-speedup-cost}
generally increase with curriculum size.
To estimate the exponent in the scaling law from Section~\ref{sec:intro}, we fit the log-excess against \(\log N\) for the teacher-curated and random-kernel curricula.
The fitted slope is \(-\gamma\).
For \opus{}, excess decreases more quickly under the teacher-curated curriculum than under the random-kernel curriculum, as reflected by the larger observed \(\gamma\) value: \(0.41\) for the teacher-curated curriculum versus \(0.26\) for the random-kernel curriculum.
We interpret this as an aggregate trend over the held-out targets, not as a
claim that every target shares the same exponent or saturation point.
Appendix~\ref{app:opus-timeopt-breakdowns} reports per-target speedup and
solve-rate curves.

The universal solvers of \citet{achille-soatto-universal-task-solvers} are
guaranteed to reach a solution eventually, given unbounded search; our extension
to practical agent loops further assumes that a solution fits within a
max token budget (Appendix~\ref{app:truncated-sampling}). Weaker agents such as \haiku{} often violate this assumption, frequently
exhausting the budget without solving; the curriculum then acts mainly by
raising the chance that an attempt finishes within the budget, a step change the
power law does not describe (Figure~\ref{fig:solve-rate-opus-haiku}b). On the two targets
where \haiku{} sometimes solves without a curriculum, this chance saturates within
a few examples and the log speedup plateaus (Figure~\ref{fig:solve-rate-opus-haiku}c).
On the other two, \haiku{} never solves, so the baseline is undefined; assuming a
small success probability restores the ordering of \(\gamma\) seen for \opus{},
though the magnitudes depend on that assumption
(Appendix~\ref{app:haiku-timeopt-results}).

\subsection{Selecting curricula using spec lift}
\label{sec:results-likelihood-lift}

\begin{figure*}[!t]
\centering
\includegraphics[width=\linewidth]{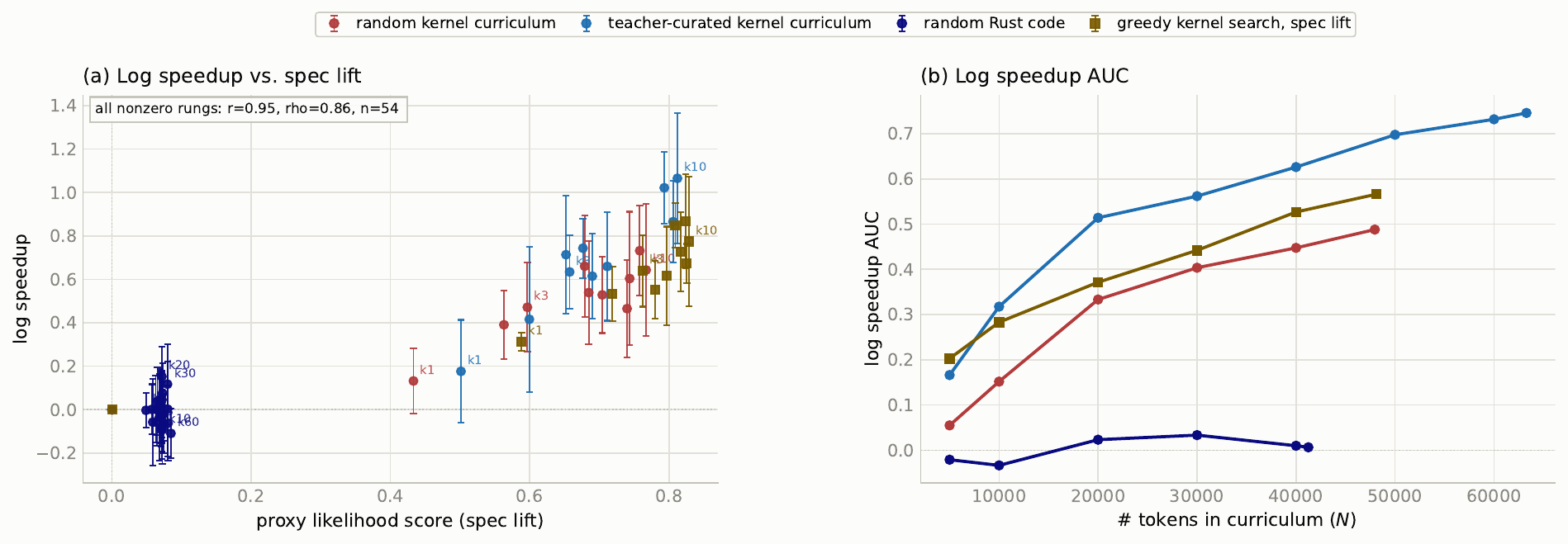}
\caption{\textbf{A proxy likelihood score tracks downstream curriculum value.}
\textit{Left:} Downstream log speedup versus proxy likelihood score
(spec lift) for candidate curricula:
\(\log\frac{\bar{T}_{0}}{\bar{T}(N)}\) versus
\(\frac{\log p_{\mathrm{ref}}(T_{\mathrm{spec}}\mid X',C_{a,k})-
\log p_{\mathrm{ref}}(T_{\mathrm{spec}}\mid X')}{\lvert T_{\mathrm{spec}}\rvert}\).
The x-axis score is computed with \glm{}, while the
downstream speedups are measured using \opus{} searches.
\textit{Right:} Log-speedup AUC,
\(\frac{1}{N}\int_0^N \log\frac{\bar{T}_{0}}{\bar{T}(n)}\,dn\), for the
greedy curriculum constructed from this score as the token budget grows. The
greedy series repeatedly adds the remaining train kernel with the largest
spec lift.}
\label{fig:spec-lift-auc}
\end{figure*}

We next ask whether an offline metric can predict which examples
will be useful before the search agent attempts to solve the target task. We use
\emph{spec lift}: the per-token increase in model likelihood
of the fixed target specification when a candidate curriculum is supplied. Here, the
target specification \(T_{\mathrm{spec}}\) is an unimplemented target task function together
with its fixed signature, correctness contract, and the specification
definitions used by that contract (see the ``Initial project state'' panel in
Figure~\ref{fig:autohelix-loop} in Appendix~\ref{app:seed-project-layout} for an example). A reference model
(\glm{})\footnote{The reference model and search agent can use the same
underlying model. In our setup, we do not have access to logits for \opus{}
or \haiku{}, so we use \glm{} (\texttt{glm-5.3-flash-fp8}) for likelihood scoring as a proxy.} scores the likelihood
of this existing text under
each candidate curriculum; it does not attempt to implement the function.
No generated target implementation or search trajectory is used to compute the
score. We compare curricula using the same specification and can select a curriculum
before the search agent attempts to solve the target task. The search agent (e.g., \opus{}) then uses
the selected curriculum to generate and submit candidate implementations,
which the verifier checks against the fixed specification.

For each candidate curriculum \(C_{a,k}\), a reference model scores the per-token
likelihood lift that the curriculum gives this specification, relative to the fixed source context
\(X' := X \setminus T_{\mathrm{spec}}\):
\[
    s(C_{a,k})
    =
    \frac{
        \log p_{\mathrm{ref}}(T_{\mathrm{spec}} \mid X', C_{a,k})
        -
        \log p_{\mathrm{ref}}(T_{\mathrm{spec}} \mid X')
    }{\lvert T_{\mathrm{spec}}\rvert}.
\]
The intuition behind the metric is that curricula which make successful
solution trajectories more likely should reduce search cost. If each attempt
succeeds with probability \(\rho\), expected time-to-solve scales roughly as
\(1/\rho\). For hard targets, however, a successful trajectory \(h^\star\) may not
be available when we need to construct the curriculum. We therefore score the
target specification \(T_{\mathrm{spec}}\) instead of \(h^\star\), allowing us to curate
curricula before the search agent attempts to solve the target task, without requiring a verified
target solution.

Figure~\ref{fig:spec-lift-auc}a supports this intuition:
across curriculum types, spec lift is strongly correlated with downstream
\opus{} log speedup (\(r=0.95\)), and random Rust code sits near zero on both
axes. This suggests a direct way to construct curricula under a token budget:
prefer candidates with larger spec lift. We instantiate this rule greedily over
the fixed train-kernel pool. Starting from \(C=\emptyset\) and remaining set
\(R\), we repeatedly add \(x^\star=\arg\max_{x\in R}s(C\cup\{x\})\), remove
\(x^\star\) from \(R\), and read off prefixes of the resulting order under each
token budget. Figure~\ref{fig:spec-lift-auc}b shows that the
resulting curriculum's log-speedup AUC (which rewards reaching larger speedup early) grows with the token budget, exceeding
the random kernel curriculum at every budget.

\subsection{Curriculum lowers economic cost and increases solve rate for weaker agents}
\label{sec:results-cost-weaker-agents}

\begin{figure*}[!t]
\centering
\includegraphics[width=\linewidth]{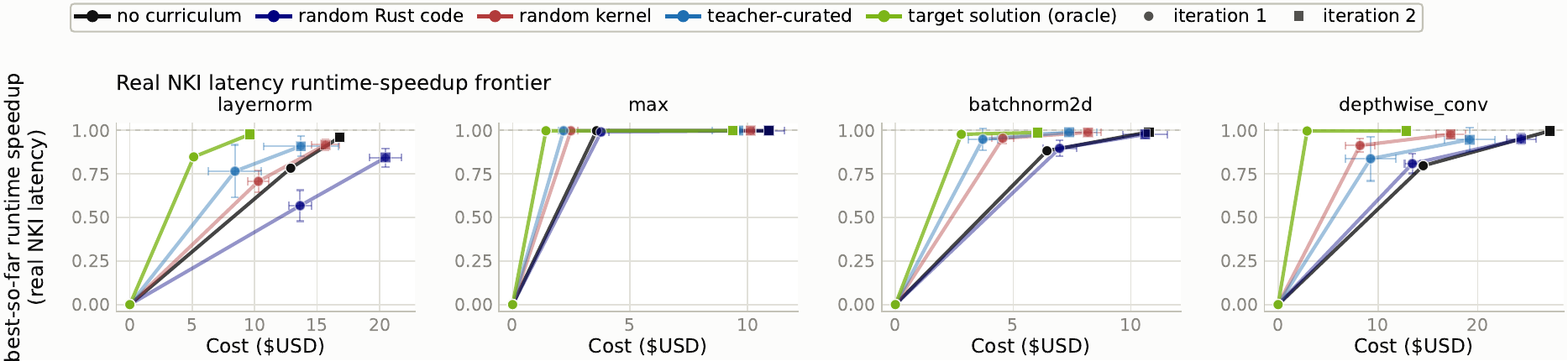}
\caption{\textbf{Verified curriculum gains transfer to executable \nki{}
kernels.}
Best-so-far measured \nki{} runtime speedup against cumulative search cost
(\$USD), after transpiling accepted Rust/\verus{} implementations to Python
\nki{} kernels. For target \(j\), the plotted value is
\(\frac{r^\star_{j,\mathrm{NKI}}}{r_{j,\mathrm{NKI},\mathrm{best}}(c)}\),
where \(r^\star_{j,\mathrm{NKI}}\) is the best measured runtime achieved across
all our experiments for that target and
\(r_{j,\mathrm{NKI},\mathrm{best}}(c)\) is the best measured runtime found so far
at cumulative cost \(c\). Thus \(1\) marks the target-specific frontier.
Curriculum reaches better runtime at the same search cost until this frontier
saturates.}
\label{fig:nki-real-timing}
\end{figure*}

\textbf{The scaling curve helps identify a cost-optimal curriculum size.}
Lower time-to-solve reduces generation cost, but curriculum memory is paid as
prefill before the target attempt begins. The middle panel of
Figure~\ref{fig:opus-timeopt-speedup-cost} adds this prefill cost to the
generation cost of reaching the first accepted verified solution. At small
curriculum sizes, added kernels can pay for themselves by shortening the search.
At large sizes, extra kernels can add more prefill cost than they save. The best
curriculum size is the point where additional time-to-solve gains no longer
offset additional prefill cost, not necessarily the largest memory budget.
For the teacher-curated curriculum, the lowest displayed normalized total cost is
about \(0.48\times\) the no-curriculum cost, or \(52\%\) lower.
This accounting includes the inference cost paid during target solving,
including curriculum prefill and agent generation. It does not include the
one-time cost of constructing the curriculum pool.

For a weaker model, curriculum changes whether the agent solves at all.
Figure~\ref{fig:solve-rate-opus-haiku} compares
aggregate solve rate for \opus{} and \haiku{}. \opus{} stays near 1.0 solve-rate uniformly across curriculum length, so
curriculum mainly changes efficiency. \haiku{} has a much lower solve rate
without task-relevant curriculum, so curriculum enables the agent to solve the task. Random Rust context does not close this gap.

\subsection{Verified curriculum gains transfer to executable \nki{} kernels}
\label{sec:results-hardware-frontiers}

Beyond reducing output-token time-to-solve, we also evaluate whether accepted solutions
lead to faster kernels. During search, the acceptance gate uses the timing simulator as
the runtime objective, so Figure~\ref{fig:app-simulator-nki-runtime-frontiers}
in Appendix~\ref{app:runtime-frontiers} plots best-so-far
simulator-runtime frontiers against search cost. The verified curriculum
improves the runtime frontier as well: at the same search cost, it reaches better
simulated kernel performance until the target-specific frontier saturates. To
check that these gains are not merely artifacts of the simulator, we transpile
the same accepted Rust/\verus{} implementations to Python \nki{} kernels, run
them on the Neuron stack, and compare matched simulator and \nki{} rankings.
The measured \nki{} results in Figure~\ref{fig:nki-real-timing} show that the simulator preserves enough of the
runtime ordering to be useful as a proxy. The proof certifies the Rust/\verus{}
representation; the measured \nki{} panel evaluates the corresponding
transpiled executable kernel. Appendix~\ref{app:kernel-runtime-measurement}
specifies both timing protocols, including benchmark shapes and aggregation
across shapes. Additional runtime frontiers, including ten-iteration simulator
runs, appear in Appendix~\ref{app:runtime-frontiers}.

\section{Qualitative Analysis: Hardening Acceptance Criteria}
\label{sec:qualitative-acceptance}

We observed reward hacking and other failure modes in the agent's initial behavior,
which motivated hardening the acceptance criteria beyond raw verification
success. Passing the \verus{} contract is necessary, but it does not always mean
the agent solved the task we intended. A run can verify while changing the
contract, relying on a fake primitive, computing through scalar
\texttt{get}/\texttt{set} paths, padding the code with unused operations, or
ignoring most of the supplied curriculum.
Figure~\ref{fig:acceptance-hardening-example} illustrates one such failure and
how an additional acceptance criterion changes what the acceptance gate accepts.
Table~\ref{tab:qualitative-acceptance-failures} in
Appendix~\ref{app:judge-rubric} summarizes the broader set of acceptance
criteria used in our experiments.

\begin{figure*}[t]
\centering
\setlength{\fboxsep}{6pt}
\begin{tabular}{@{}c@{\hspace{0.025\linewidth}}c@{}}
\fcolorbox{red!55!black}{gray!3}{\begin{minipage}[t][2.15in][t]{0.43\linewidth}
\vspace{0pt}
\textbf{Before acceptance hardening}\\[-0.1em]
{\scriptsize Scalar \texttt{get}/\texttt{set} path}\\[0.45em]
{\ttfamily\scriptsize\raggedright
\textcolor{green!45!black}{// Task: row-wise maximum.}\par
\textcolor{green!45!black}{// x: [rows, cols] -> out: [rows, 1]}\par
\textcolor{green!45!black}{// out[i, 0] = max\_j x[i, j]}\par
\textcolor{blue!65!black}{pub fn} max(x, out) \{\par
\hspace*{1em}...\par
\hspace*{1em}\textcolor{blue!65!black}{for} i in 0..rows \{\par
\hspace*{2em}\textcolor{blue!65!black}{let mut} m =
\textcolor{red!65!black}{x.get}(i, 0);\par
\hspace*{2em}\textcolor{blue!65!black}{for} j in 1..cols \{\par
\hspace*{3em}\textcolor{blue!65!black}{let} v =
\textcolor{red!65!black}{x.get}(i, j);\par
\hspace*{3em}\textcolor{blue!65!black}{if} v > m \{ m = v; \}\par
\hspace*{2em}\}\par
\hspace*{2em}\textcolor{red!65!black}{out.set}(i, 0, m);\par
\hspace*{1em}\}\par
\hspace*{1em}...\par
\}\par
}
\vfill
\hrule
\vspace{0.35em}
{\scriptsize
\textbf{\verus{} contract:} \textcolor{green!45!black}{\textbf{PASS}}
\hfill
\textbf{No scalar bypass:} \textcolor{red!65!black}{\textbf{FAIL}}
}
\end{minipage}}
&
\fcolorbox{green!45!black}{gray!3}{\begin{minipage}[t][2.15in][t]{0.43\linewidth}
\vspace{0pt}
\textbf{After acceptance hardening}\\[-0.1em]
{\scriptsize DMA + vector-engine path}\\[0.45em]
{\ttfamily\scriptsize\raggedright
\textcolor{green!45!black}{// Task: row-wise maximum.}\par
\textcolor{green!45!black}{// x: [rows, cols] -> out: [rows, 1]}\par
\textcolor{green!45!black}{// out[i, 0] = max\_j x[i, j]}\par
\textcolor{blue!65!black}{pub fn} max(x, out) \{\par
\hspace*{1em}...\par
\hspace*{1em}\textcolor{blue!65!black}{let} rect =
Rect::new(r0, 0, PMAX, cols);\par
\hspace*{1em}\textcolor{blue!65!black}{let} x\_tile =
\textcolor{teal!65!black}{dma\_copy\_load}(x, rect);\par
\hspace*{1em}\textcolor{blue!65!black}{let} col =\par
\hspace*{2em}\textcolor{teal!65!black}{tensor\_reduce\_max\_axis1}
(\&x\_tile);\par
\hspace*{1em}\textcolor{blue!65!black}{let} out\_rect =
Rect::new(r0, 0, PMAX, 1);\par
\hspace*{1em}\textcolor{teal!65!black}{dma\_copy\_store}
(out, out\_rect, \&col);\par
\hspace*{1em}...\par
\}\par
}
\vfill
\hrule
\vspace{0.35em}
{\scriptsize
\textbf{\verus{} contract:} \textcolor{green!45!black}{\textbf{PASS}}
\hfill
\textbf{No scalar bypass:} \textcolor{green!45!black}{\textbf{PASS}}
}
\end{minipage}}
\end{tabular}
\caption{\textbf{Acceptance hardening prevents termination at a scalar
shortcut.}
In this illustrative example for the held-out target task \texttt{max}, both
candidates compute one maximum per input row and satisfy the \verus{} contract.
Before hardening the acceptance criteria, the scalar
\texttt{get}/\texttt{set} implementation on the left could terminate the
search. Direct \texttt{get}/\texttt{set} calls are element-level accessors in
the Rust model, not \nki{} ISA operations, so they bypass the intended DMA,
tile, and vector-engine path. After adding the no-scalar-bypass check, that
candidate is rejected after generation and the search continues until it
produces the \nki{}-style implementation on the right. Ellipses omit unchanged
contracts, tiling setup, and proof annotations.}
\label{fig:acceptance-hardening-example}
\end{figure*}

These examples illustrate the hardening pattern. Failure modes that can be
specified mechanically are promoted to deterministic gates: byte-freezing the
contract and trusted substrate, banning proof hatches, enforcing the real ISA
allowlist, counting scalar \texttt{get}/\texttt{set} sites, detecting dead
operation results, and checking transcript read coverage. The LLM judge is
reserved for residual semantic cases, such as whether the implementation is
recognizably the named algorithm or whether technically used operations are
still padding. In this sense, the rubric is not an auxiliary score layered on
top of verification; it is the calibration procedure that turns proof success
into a usable acceptance signal for the experiment.

\section{Conclusion}
\label{sec:next-steps}

We studied how curriculum size and composition affect the cost of reaching a
verified solution in \trainium{} kernel generation. We find task-relevant curricula
outperform generic verified code, with log-speedup following an approximate
power law in curriculum size; curated curricula reach about a \(2.9\times\)
output-token speedup and \(52\%\) lower solve cost, including prefill.
Spec lift provides an offline score for selecting
curriculum examples. Curriculum also improves solve rates for weaker agents
and helps agents find faster executable \nki{} kernels at a fixed search budget.

Our experiments isolate the effect of curriculum size and composition while
keeping the search procedure fixed, and we evaluate targets within
the current Rust/\verus{}-to-\nki{} substrate. Future work can test whether
these gains persist on harder kernels and relax the fixed choices made here,
including the curriculum, the search procedure, and the degree of coordination
between parallel agents.

\paragraph{Broader operation coverage and harder kernels.}
We could expand the Rust/\verus{} substrate to support more \nki{} operations,
with corresponding specifications, timing models, and translation support.
This would enable evaluation on more difficult held-out kernels, including
fused operators with more complex tiling, data movement, and proof obligations.
Keeping these targets out of curriculum construction would test whether
curriculum reduces search cost and improves executable kernel performance as
implementation and verification become harder.

\paragraph{Curriculum meta-optimization.}
An optimized curriculum could make many later kernel searches cheaper,
allowing its construction cost to be amortized across tasks.
An outer search loop could select or edit curriculum examples, scoring
each proposal through fresh kernel-solving runs. We could optimize two
objectives separately: output tokens to an accepted solution, and kernel
runtime at a fixed search budget. We would test the resulting curricula on
tasks excluded from optimization and report construction cost alongside
downstream savings.

\paragraph{Beam search and communicating parallel agents.}
The current search keeps a single best state. Beam search could retain
promising algorithms that greedy updates discard before they are sufficiently
tuned~\citep{sankalp2026autoresearch,eliana2026autoresearch}: we could maintain
\(b\) kernel states, give each continuation \(r\) iterations, and keep
the \(b\) fastest verified candidates, letting branches temporarily regress in
runtime. Alternatively, \(k\) parallel
agents could share verified code, lemmas, profiling results, and failed
experiments to avoid duplicated work and combine complementary
improvements~\citep{park2026communication}. We would compare both with
independent search at the same total budget, counting every worker's tokens and
communication.

\clearpage
\twocolumn
\bibliographystyle{icml2026}
\bibliography{references}

\clearpage
\onecolumn
\appendix
\section*{Appendix}
\section{Verified \trainium{}/\nki-style Kernel Details}
\label{app:verified-kernels}

\subsection{NKI kernels}

\nki{} is AWS Neuron's low-level interface for writing custom kernels for
\trainium{} and Inferentia accelerator chips.
This project focuses on \trainium{} kernels. A
\nki{} kernel receives input and output tensors in HBM, the large external
device memory. It then explicitly moves pieces of those tensors into on-chip
tile memories. SBUF/SRAM holds tile data and intermediate values, while
PSUM is used mainly for matrix-multiply accumulations. Computation is expressed
through low-level \nki{} ISA operations over these
tiles~\citep{nki-docs,nki-programming-model}.

\begin{figure}[!b]
    \centering
    \begin{minipage}[t]{0.48\linewidth}
        \centering
        \includegraphics[width=\linewidth]{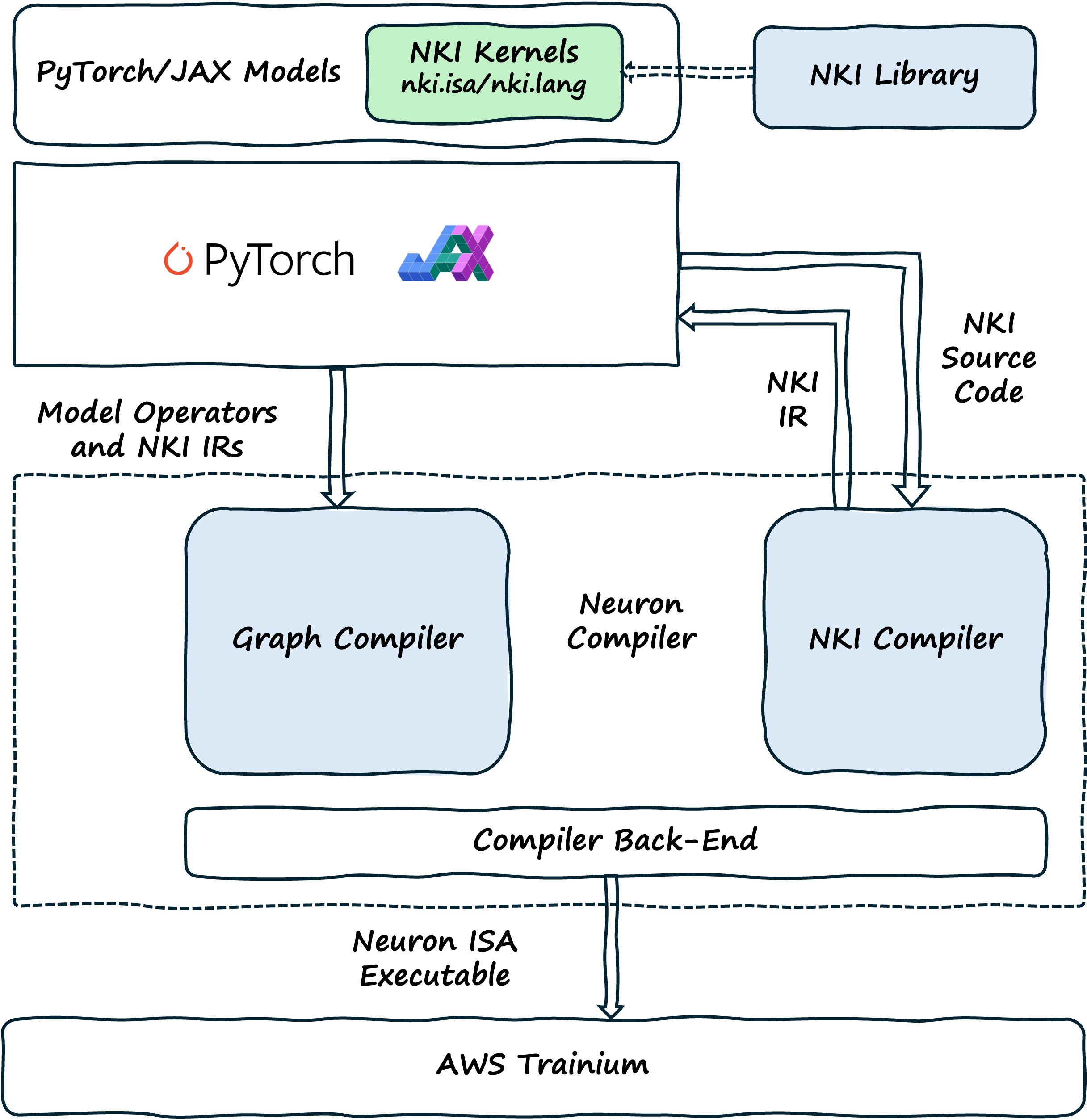}
    \end{minipage}\hfill
    \begin{minipage}[t]{0.48\linewidth}
        \centering
        \includegraphics[width=\linewidth]{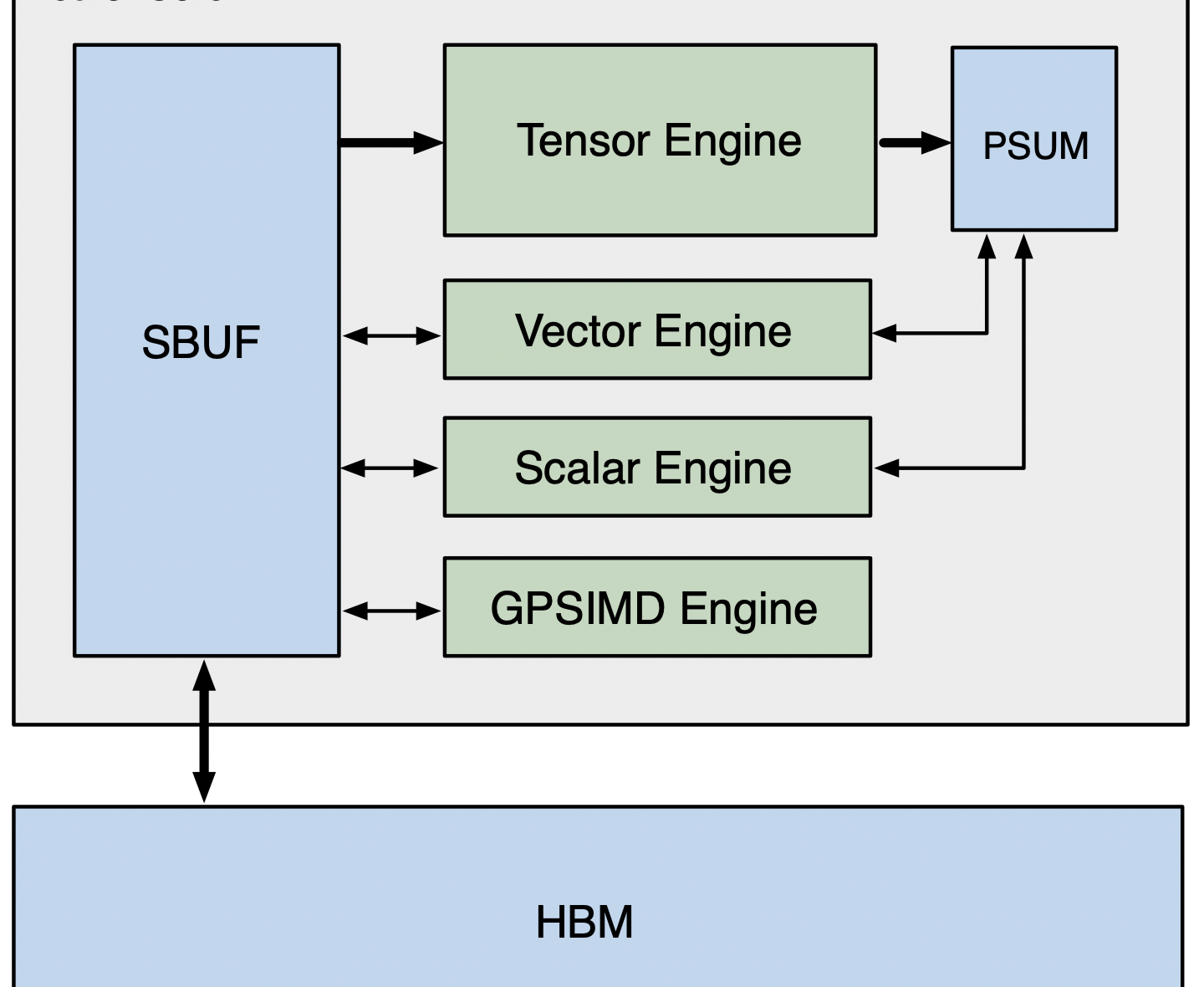}
    \end{minipage}
    \caption{\textbf{Left:} \nki{} in the Neuron software stack.
    \textbf{Right:} NeuronCore structure relevant to \nki{} kernels: data moves
    between HBM and on-chip SBUF, PSUM stores matrix-multiply accumulations,
    and compute engines operate on tile data. Source images from AWS Neuron
    documentation~\citep{nki-docs,nki-programming-model}.}
    \label{fig:nki-two-panel}
\end{figure}

For our purposes, the key point is that an \nki{} kernel is a concrete
implementation of a tensor operation. It specifies the tiles, data movement,
indexing, and primitive instructions used to realize the math.

\subsection{Rust/\verus{} kernel representation}

We cannot directly verify Python \nki{} kernels through the full production
stack. Doing so would require formalizing the Python DSL, compiler lowering,
hardware execution, and floating-point behavior. Instead, we represent the
kernel-level implementation in Rust and use \verus{} to prove that the
Rust/\verus{} representation is correct.

\verus{} is a verifier for Rust-style programs. It lets code include
mathematical specifications, preconditions, postconditions, loop invariants, and
proof lemmas, and checks those obligations statically using SMT solving rather
than runtime tests~\citep{verus}. In our setting, the Rust code is intentionally
restricted to an \nki{}-shaped vocabulary. It uses HBM tensors, on-chip tiles,
explicit DMA movement, and ISA-like primitive operations. Each primitive has a
trusted \verus{} specification describing its effect on the abstract tensor or
tile values. The proof assumes those primitive contracts and proves that the
kernel composition satisfies the task contract.

\paragraph{Correspondence.}

Table~\ref{tab:nki-verus-correspondence} gives the main correspondence between
\nki{} concepts and the Rust/\verus{} representation.

\begin{table}[t]
\centering
\caption{\textbf{The Rust/\verus{} model preserves the kernel-level objects
used in \nki{} programming.} The representation keeps HBM tensors, on-chip
tiles, explicit DMA movement, ISA-style primitives, and frozen mathematical
specifications visible to both the agent and the verifier.}
\label{tab:nki-verus-correspondence}
\begin{tabular}{@{}L{0.40\linewidth}L{0.54\linewidth}@{}}
\toprule
\nki{} concept & Rust/\verus{} representation \\
\midrule
HBM (high-bandwidth memory) tensor & \texttt{Tensor} \\
HBM shape/indexing & \texttt{rows\_spec}, \texttt{cols\_spec}, \texttt{idx}, \texttt{idx\_flat} \\
SBUF/PSUM on-chip tile memory & \texttt{Tile} \\
Tile partition bound & \texttt{PMAX} and \texttt{wf()} \\
HBM-to-tile DMA (direct memory access) load & \texttt{dma\_copy\_load} \\
Tile-to-HBM DMA store & \texttt{dma\_copy\_store} \\
\nki{} ISA (instruction set architecture) operation & Rust primitive function with a trusted \verus{} spec \\
Desired math & Frozen spec functions and final postcondition \\
\bottomrule
\end{tabular}
\end{table}

\begin{figure}[!htbp]
\centering
\includegraphics[width=\linewidth]{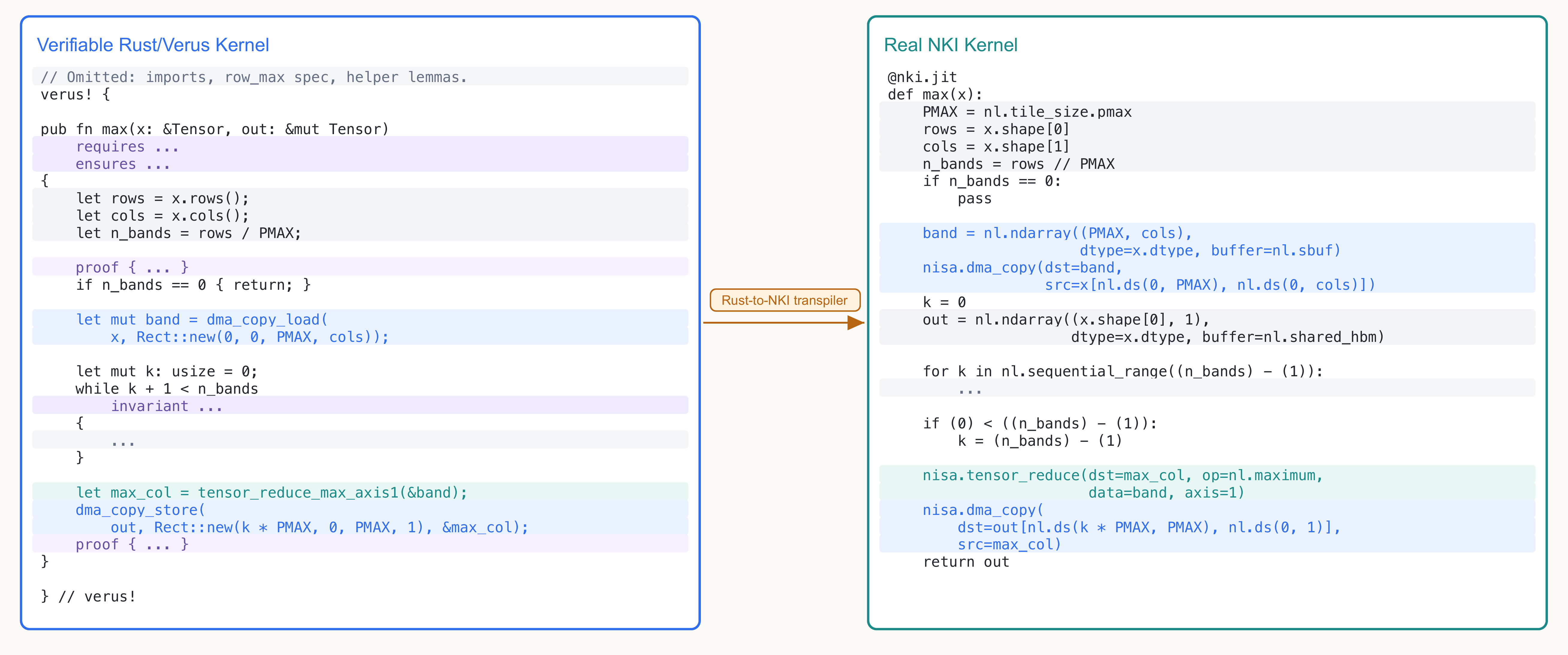}
\caption{\textbf{Accepted Rust/\verus{} kernels are transpiled into executable
Python \nki{} kernels.}
The left column shows the verified Rust/\verus{} artifact with a frozen
contract, proof annotations, and \nki{}-shaped operations. The Rust-to-\nki{}
transpiler preserves the operational kernel structure, producing the executable
Python \nki{} kernel shown at right. Code highlighting indicates specifications and proofs (purple),
data movement (blue), computation (teal), and setup and control flow (gray).}
\label{fig:rust-verus-to-nki-kernel-map}
\end{figure}

Figure~\ref{fig:rust-verus-to-nki-kernel-map} shows a verified Rust/\verus{}
kernel and the transpiled Python \nki{} kernel it produces.

\texttt{Tensor} represents HBM-resident data as a flat buffer together with
logical shape information. \texttt{Tile} represents the two-dimensional data
that an \nki{} primitive operates on in on-chip memory. This representation
does not try to distinguish every hardware behavior of SBUF and PSUM. Instead,
it preserves the kernel-level structure we want agents to construct. This
includes bounded tile shapes, explicit copies between tensors and tiles, and
primitive operations with stated input/output contracts.

\subsection{Target tasks and proof claim}

For each target task, the agent receives an unimplemented kernel function with a
frozen contract, as illustrated in Figure~\ref{fig:autohelix-loop}. The frozen part includes the function
signature, shape and well-formedness assumptions, the mathematical
specification of the desired output, the final postcondition, and the trusted
specifications for the primitive operations. The agent fills in the
implementation body and may add local assertions, loop invariants, and helper
lemmas needed to complete the proof. A valid solution cannot weaken the
contract or change the trusted primitive specifications.

\verus{} accepts a solution only if it proves that every input satisfying the
task preconditions produces an output satisfying the postcondition. The intended
solution is an \nki{}-structured kernel. It composes the Rust functions for DMA
and ISA-style primitives rather than replacing the kernel with unrelated scalar
code. Later acceptance checks enforce this boundary. This section only defines
that boundary.

The result is a functional-correctness proof over the scalar semantics of the
Rust/\verus{} kernel representation. It does not by itself prove that a Python
\nki{} translation, the Neuron compiler, hardware scheduling, or exact IEEE
floating-point execution on hardware is correct.

\paragraph{Connection to real \nki{}.}

Because the Rust program uses an \nki{}-shaped vocabulary, the artifact is a
verified implementation together with its proof, rather than a generic reference
implementation. This structure supports proxy timing estimates over those DMA
and ISA-style operations, and it can guide translation back into Python \nki{}.
The translated kernel still has to be run, tested, and profiled in the real
Neuron stack. The proof certifies the Rust/\verus{} representation.

\section{Theory}
\label{app:theory}

\subsection{Setup}

This appendix specializes the time-to-solve view of verifier-guided agents
developed by \cite{achille-soatto-universal-task-solvers}.
We treat output tokens as a concrete proxy for search time in our empirical
curriculum setting.

\paragraph{Notation.}

\begin{center}
\small
\begin{tabular}{@{}ll@{}}
\toprule
Symbol & Meaning \\
\midrule
$\pi_\theta$ & agent. \\
$q$ & data-generating process. \\
$h, \:T(h)=m$ & optimal solution trajectory and its length. \\
$D, 
\:N$ & the curriculum \(C\) of Section~\ref{sec:experimental-setup} and its token count. \\
$\tau_{\pi_\theta}(h)$ & solve time given no memory. \\
$\tau_{\pi_\theta}(h \mid D)$ & solve time given memory. \\
$\beta \in (0,1)$ & tail exponent of useful facts; this is a property of $q$. \\
\bottomrule
\end{tabular}
\end{center}

Learning from $D$ helps search by making the solution trajectory more likely
under the agent. We measure this with the \emph{code length}
$\ell_{\pi_\theta}(h) := -\log \pi_\theta(h)$, the number of bits needed to
encode $h$ under the agent, and its conditional counterpart
$\ell_{\pi_\theta}(h \mid D) := -\log \pi_\theta(h \mid D)$ after the agent has
seen $D$, e.g.\ in context. The reduction in code length defines the
$\pi_\theta$-algorithmic mutual information between $h$ and $D$
\citep[Eq.~18]{achille-soatto-universal-task-solvers}:
\[
    I_{\pi_\theta}(h : D) := \ell_{\pi_\theta}(h) - \ell_{\pi_\theta}(h \mid D).
\]
In the idealized case where the agent is the universal prior
$\mathbf{m}(h) \propto 2^{-K(h)}$, the best possible compressor, code length
becomes Kolmogorov complexity and, up to lower-order terms, this reduces to
the standard algorithmic mutual information
\[
    I(h : D) = K(h) - K(h \mid D) = K(h) + K(D) - K(Dh).
\]

If the expected time for an agent to find a fixed solution $h$ is
$\tau_{\pi_\theta}(h) = T(h)/\pi_\theta(h)$,\footnote{This holds exactly for time-weighted sampling
\citep[Theorem~8]{achille-soatto-universal-task-solvers}. Plain sampling with a
length cutoff, closer to practical agents, adds a bounded correction; we analyze
this case in Appendix~\ref{app:truncated-sampling}.} then the log speedup from
data $D$ equals this quantity
\citep[Theorem~11]{achille-soatto-universal-task-solvers}:
\[
    \log \frac{\tau_{\pi_\theta}(h)}{\tau_{\pi_\theta}(h \mid D)}
    =
    I_{\pi_\theta}(h : D).
\]
A timing measurement is thus an information measurement.
To predict how this speedup grows with curriculum size, we follow
\citet{achille-soatto-universal-task-solvers} in using the ideal quantity
$I(h:D)$ as a proxy for the best achievable speedup, and need an assumption
about how $I(h:D)$ scales with the lengths of $h$ and $D$.

\paragraph{Generalized Hilberg scaling.}
Following \citet[Definition~5]{achille-soatto-universal-task-solvers}, let
$X_n = x_{1:n}$ and $Y_m = x_{n:n+m}$ be consecutive segments of data generated
by a stochastic process. The process has \emph{generalized Hilberg's law (GHL)
scaling} if
\[
    I(X_n : Y_m) \propto n^\beta + m^\beta - (n+m)^\beta,
    \qquad 0 < \beta < 1.
\]
This reduces to the standard Hilberg law, $I(X_n : Y_n) \propto n^\beta$, when
$n = m$. Intuitively, GHL
scaling holds when the data-generating process references an unbounded set of
fixed facts with a heavy-tailed frequency distribution, which is the role of
$\beta$ in our notation. We take the curriculum $D$ as $X_n$ with $n = N$, and
the solution trajectory $h$ as $Y_m$ with $m = T(h)$. Like
\citet{achille-soatto-universal-task-solvers}, we set the proportionality
constant to one.

Therefore,
\[
    I(h:D) = N^\beta + T(h)^\beta - (N+T(h))^\beta.
\]

\subsection{Scaling Law: $N \gg m$}
\label{app:theory-corollary}
We now specialize GHL scaling to curricula much longer than the solution trajectory.

Let $m = T(h)$, write $T(N) := \tau_{\pi_\theta}(h \mid D)$ for a curriculum of
$N$ tokens and $T_0 := \tau_{\pi_\theta}(h)$, and let
$T_\infty := \lim_{N\to\infty} T(N)$, the fastest solve time attainable with
perfect memory.

\begin{corollary}[Curriculum scaling law]\label{cor:curriculum-scaling}
Assume GHL scaling as defined above, and that the log speedup equals $I(h:D)$
\citep[Theorem~11]{achille-soatto-universal-task-solvers}. Then the excess log
time
\[
  E(N) := \log\frac{T_0}{T_\infty} - \log\frac{T_0}{T(N)}
        = \log T(N) - \log T_\infty
\]
satisfies $E(N) = (N+m)^\beta - N^\beta$, and as $N/m \to \infty$, the log
speedup and log excess satisfy
\[
  \log\frac{T_0}{T(N)} = m^\beta - \beta m\, N^{-(1-\beta)}\big(1+O(m/N)\big),
  \qquad
  \log E(N) = \log(\beta m) - (1-\beta)\log N + O(m/N).
\]
That is, $\log E(N)$ is asymptotically linear in $\log N$ with slope $-(1-\beta)$.
\end{corollary}

\begin{proof}
\emph{Step 1: log speedup at finite $N$.} By the information-is-speed identity,
the log speedup from the curriculum equals $I(h:D)$. Under GHL scaling with
$n = N$ and $m = T(h)$, this gives
\[
  \log\frac{T_0}{T(N)} = N^\beta + m^\beta - (N+m)^\beta.
\]

\emph{Step 2: expansion and maximum log speedup.} Write Step~1 as
$\log\frac{T_0}{T(N)} = m^\beta - \Delta(N)$ with
$\Delta(N) := (N+m)^\beta - N^\beta = N^\beta\big[(1+m/N)^\beta - 1\big]$.
Taylor expanding $(1+x)^\beta - 1 = \beta x\,(1+O(x))$ at $x = m/N$ gives
\[
  \Delta(N) = \beta m\, N^{-(1-\beta)}\,\big(1+O(m/N)\big),
  \qquad\text{so}\qquad
  \log\frac{T_0}{T(N)} = m^\beta - \beta m\, N^{-(1-\beta)}\big(1+O(m/N)\big).
\]
Since $\beta<1$, $\Delta(N)\to 0$ as $N\to\infty$, so the maximum log speedup is
$\log\frac{T_0}{T_\infty} = m^\beta$, set by the solution length alone.

\emph{Step 3: excess and logarithms.} Subtracting Step~1 from this limit cancels
the $m^\beta$ terms, so $E(N) = \Delta(N)$. Taking logarithms and using
$\log(1+O(m/N)) = O(m/N)$ as $m/N\rightarrow0$,
\[
  \log E(N) = \log(\beta m) - (1-\beta)\log N + O(m/N),
\]
a line in $\log N$ with slope $-(1-\beta)$ and intercept $\log(\beta m)$.
\end{proof}

This is the time-scaling law of
\citet[Theorem~13]{achille-soatto-universal-task-solvers}, restated as the
log-excess form we fit in Section~\ref{sec:experimental-setup}. In the main
text we write \(S(N) := T_0/T(N)\) and \(\gamma := 1-\beta\), so that
Corollary~\ref{cor:curriculum-scaling} reads
\(\log S(N) \approx \log S_\infty - c\,N^{-\gamma}\) with
\(\log S_\infty = m^\beta\) and \(c = \beta m\).

\begin{remark}
Smaller $\beta$ gives a steeper slope and faster decay of the excess. Under
random sampling, fact $k$ appears after roughly $k^{1/\beta}$ tokens, while a
teacher can state it in $O(1)$ tokens, which is why curriculum composition can
change the effective $\beta$.
\end{remark}

\subsection{Scaling Law: $N = m$}
\label{app:theory-power-law}

When the curriculum is comparable in length to the solution trajectory, the
$N \gg m$ expansion no longer applies. At the matched scale $N = m$, GHL scaling
instead gives an exact power law in the log speedup itself.

\begin{corollary}[Matched-scale scaling law]\label{cor:matched-scaling}
Under the assumptions of Corollary~\ref{cor:curriculum-scaling}, if $N = m$, then
\[
  \log\frac{T_0}{T(N)} = (2-2^\beta)\,N^\beta,
  \qquad
  \log\log\frac{T_0}{T(N)} = \log(2-2^\beta) + \beta\log N.
\]
That is, the log speedup is linear in $\log N$ on a log scale with slope $\beta$.
\end{corollary}

\begin{proof}
Setting $m = N$ in Step~1 of the proof of Corollary~\ref{cor:curriculum-scaling},
$\log\frac{T_0}{T(N)} = N^\beta + N^\beta - (2N)^\beta = (2-2^\beta)N^\beta$.
Since $0<\beta<1$, $2-2^\beta>0$, so taking logarithms gives the second identity.
\end{proof}

\section{Time-Scaling Under a Length Cutoff}
\label{app:truncated-sampling}

The search-time assumption behind Appendix~\ref{app:theory}, that a solution
$h$ is found in expected time $\tau_{\pi_\theta}(h) = T(h)/\pi_\theta(h)$, is realized by the
time-weighted sampler $\pi_t \propto \pi_\theta / T$
\citep[Theorem~8]{achille-soatto-universal-task-solvers}. This sampler is not implementable by
practical agents, since it requires knowing each
trajectory's length in advance. 

Here we study a regime more similar to the practical setup in
Section~\ref{sec:experimental-setup},
 in which the agent refuses to run
any single trajectory past a length cutoff $T_{\max}$, and show it inherits the
same ceiling on the speedup up to a bounded correction.\footnote{Provided the
cutoff admits the solution trajectory, $T_{\max}\ge T(h^*)$; the correction is
then at most $\log(T_{\max}/T(h^*))$.}
We derive its scaling law, which turns out to be the untruncated law plus an
explicit, boundable correction.

\subsection{Setup and notation}

We use the notation of Appendix~\ref{app:theory}. All trajectory probabilities are implicitly
conditioned on the problem instance. In addition:

\begin{itemize}
    \item A verifier labels each terminated trajectory correct or not; let
    $\mathcal{C}$ be the set of \emph{correct} trajectories.
    \item $\tau_{\pi_\theta}(h^*):=\min_{h\in\mathcal{C}} T(h)/\pi_\theta(h)=T(h^*)/\pi_\theta(h^*)$:
    the proper time (expected solve time), minimized over correct trajectories; the
    minimizer $h^*\in\mathcal{C}$ is the \emph{target}.
    \item $T_{\max}$: the per-trajectory length cutoff (budget). We assume it admits
    the target, $T(h^*)\le T_{\max}$.
\end{itemize}

\subsection{Truncated sampler}
\label{app:truncated-samplers}

The agent sequentially draws trajectories i.i.d.\ from the policy $\pi_\theta$,
running each until it terminates or reaches step $T_{\max}$, where it is killed,
and restarting until the target is produced. We track the expected cost
$\mathbb{E}[T_{\mathrm{total}}]$, the total tokens generated until the target
$h^*$ is produced, which upper-bounds the true cost since a real agent halts on
\emph{any} correct trajectory $h\in\mathcal{C}$. Each attempt costs
$\min(T(h),T_{\max})$, so the expected \emph{per-attempt cost} is
\[
    M_{\pi_\theta}(T_{\max})
    :=
    \mathbb{E}_{\pi_\theta}\!\big[\min(T(h),T_{\max})\big].
\]
Since $h^*$ fits within the budget, it contributes $\pi_\theta(h^*)\,T(h^*)$ to
this expectation, and no attempt costs more than $T_{\max}$, so
\begin{equation}
    \pi_\theta(h^*)\,T(h^*)
    \;\le\;
    M_{\pi_\theta}(T_{\max})
    \;\le\;
    T_{\max}.
    \label{eq:ts-ordering}
\end{equation}

\begin{proposition}[Truncated sampler]\label{prop:clipping-sampler}
Assume $T(h^*)\le T_{\max}$. Under the clipping policy at cutoff
$T_{\max}$,
\[
    \mathbb{E}[T_{\mathrm{total}}]
    =
    \frac{M_{\pi_\theta}(T_{\max})}{\pi_\theta(h^*)}
    \;\le\;
    \frac{T_{\max}}{T(h^*)}\,\tau_{\pi_\theta}(h^*).
\]
\end{proposition}

\begin{proof}
Draw full trajectories i.i.d.\ from $\pi_\theta$. An attempt succeeds iff it equals
$h^*$, which has probability $\pi_\theta(h^*)$ and always terminates within budget.
The cost of any single attempt --- success or not --- is $\min(T(h),T_{\max})$, with
unconditional mean $M_{\pi_\theta}(T_{\max})$. Conditioning on the first
attempt and using memorylessness,
\[
    \mathbb{E}[T_{\mathrm{total}}]
    =
    M_{\pi_\theta}(T_{\max})
    + \big(1-\pi_\theta(h^*)\big)\,\mathbb{E}[T_{\mathrm{total}}]
    \;\;\Longrightarrow\;\;
    \mathbb{E}[T_{\mathrm{total}}]
    =
    \frac{M_{\pi_\theta}(T_{\max})}{\pi_\theta(h^*)}.
\]
The bound follows from $M_{\pi_\theta}\le T_{\max}$
in~\eqref{eq:ts-ordering} and $\tau_{\pi_\theta}(h^*)=T(h^*)/\pi_\theta(h^*)$.
\end{proof}

\begin{remark}
By the bound in Proposition~\ref{prop:clipping-sampler}, clipping exceeds the
proper time by at most the constant factor $T_{\max}/T(h^*)$.
If overflowing trajectories could instead be discarded at no cost, the same
argument applies with $\mathbb{E}_{\pi_\theta}\!\big[T(h)\,\mathbf{1}\{T(h)\le T_{\max}\}\big]
\le M_{\pi_\theta}(T_{\max})$ in place of $M_{\pi_\theta}(T_{\max})$, giving a
smaller expected cost. 
\end{remark}

\subsection{Time-scaling law with correction}

We now ask, as in the preceding theory appendix, how the expected search cost improves
after training on $D$. Write $\pi_\theta(\cdot\mid D)$ for the trained model,
$M_{\pi_\theta\mid D}$ for the corresponding per-attempt cost under it, and
$\mathbb{E}[T_{\mathrm{total}}\mid D]$ for the expected cost when sampling from
$\pi_\theta(\cdot\mid D)$.

\begin{proposition}[Truncated time-scaling law]\label{prop:truncated-scaling}
Under the clipping policy,
\[
    \log\frac{\mathbb{E}[T_{\mathrm{total}}]}{\mathbb{E}[T_{\mathrm{total}}\mid D]}
    =
    \underbrace{I_{\pi_\theta}(h^*:D)}_{\text{untruncated speed-up}}
    +
    \underbrace{g_N}_{\text{truncation correction}},
    \qquad
    g_N
    :=
    \log\frac{M_{\pi_\theta}(T_{\max})}{M_{\pi_\theta\mid D}(T_{\max})}.
\]
Under the generalized Hilberg scaling, taking $I_{\pi_\theta}(h^*:D)$ at its
ideal value in the $N\gg m$ regime of Corollary~\ref{cor:curriculum-scaling},
\[
    \log\frac{\mathbb{E}[T_{\mathrm{total}}]}{\mathbb{E}[T_{\mathrm{total}}\mid D]}
    =
    T(h^*)^\beta - \beta T(h^*)N^{-(1-\beta)} + g_N.
\]
\end{proposition}

\begin{proof}
From Proposition~\ref{prop:clipping-sampler},
$\mathbb{E}[T_{\mathrm{total}}]=M_{\pi_\theta}/\pi_\theta(h^*)$,
\[
    \log\mathbb{E}[T_{\mathrm{total}}]
    =
    \log M_{\pi_\theta}(T_{\max}) + \ell_{\pi_\theta}(h^*).
\]
Subtracting the trained version and grouping the code-length terms,
\[
    \log\frac{\mathbb{E}[T_{\mathrm{total}}]}{\mathbb{E}[T_{\mathrm{total}}\mid D]}
    =
    \big(\ell_{\pi_\theta}(h^*)-\ell_{\pi_\theta}(h^*\mid D)\big)
    + \log\frac{M_{\pi_\theta}}{M_{\pi_\theta\mid D}}
    =
    I_{\pi_\theta}(h^*:D) + g_N.
\]
Substituting the ideal Hilberg form of $I_{\pi_\theta}(h^*:D)$ gives the second identity.
\end{proof}

\paragraph{Size of the correction.}
Clearly $g_0 = 0$. Suppose the curriculum does not lengthen attempts on average,
and attempts are on average no shorter than the target:
\[
    T(h^*) \;\le\; M_{\pi_\theta\mid D}(T_{\max}) \;\le\; M_{\pi_\theta}(T_{\max}).
\]
Then
\[
    0 \;\le\; g_N \;\le\;
    \log\frac{M_{\pi_\theta}(T_{\max})}{T(h^*)}
    \;\le\;
    \log\frac{T_{\max}}{T(h^*)},
\]
using~\eqref{eq:ts-ordering}. Two consequences:
\begin{itemize}
    \item \textbf{Same ceiling up to a bounded correction.} Truncation adds the
    term $g_N \in [0, \log(T_{\max}/T(h^*))]$ to the untruncated speed-up, so the
    truncated speed-up approaches the ceiling $T(h^*)^\beta$ of the untruncated law
    up to at most $\log(T_{\max}/T(h^*))$. If, in addition,
    $\log M_{\pi_\theta\mid D}$ depends on $D$ only through
    $\ell_{\pi_\theta}(h^*\mid D)$ and is $L$-Lipschitz in it with $L<1$, then
    $g_\infty - g_N = O(N^{-(1-\beta)})$, and the truncated log excess keeps the
    slope $-(1-\beta)$ in $\log N$ up to a shift in intercept.
    \item \textbf{Truncation can make learning more valuable.} Under this
    assumption $g_N\ge 0$, so
    the truncated speed-up \emph{exceeds} the untruncated speed-up: training both
    raises the target's probability (the $I_{\pi_\theta}(h^*:D)$ term) \emph{and} trims the heavy
    length-tail that truncated sampling would otherwise pay to validate (the
    $g_N$ term).
\end{itemize}

\section{Experimental Details}
\label{app:experiment-details}

\subsection{Agent Models}
\label{app:agent-models}

Unless otherwise noted, experiments use \opus{}
(\texttt{us.anthropic.claude-opus-4-6-v1}) with
\texttt{reasoning\_effort=high}. Weaker-agent results use \haiku{}
(\nolinkurl{us.anthropic.claude-haiku-4-5-20251001-v1:0}).

\subsection{Train/Test Split}

The curriculum pool uses a frozen deterministic split of the kernel-pool
operators. Train kernels may appear in ordinary curricula. Test kernels are held
out from ordinary curricula and are used only as target tasks or named
diagnostic conditions.

\begin{table}[!htbp]
\centering
\caption{\textbf{The train/test split fixes which kernels may appear in
ordinary curricula.} The 18 train-pool kernels are eligible for curriculum
construction, while held-out kernels are used only as target tasks or named
diagnostic conditions.}
\label{tab:train-test-split}
\small
\begin{tabular}{p{0.24\linewidth}p{0.66\linewidth}}
\toprule
Role & Kernels \\
\midrule
Train pool (18) &
\texttt{add}, \texttt{add\_relu}, \texttt{argmax}, \texttt{avgpool2d},
\texttt{bmm}, \texttt{conv2d}, \texttt{conv3d}, \texttt{cumsum},
\texttt{gelu}, \texttt{gemm}, \texttt{linear}, \texttt{log\_softmax},
\texttt{maxpool2d}, \texttt{rmsnorm},
\texttt{scaled\_dot\_product\_attention}, \texttt{softmax}, \texttt{sub},
\texttt{sum} \\
Held-out split (10) &
\texttt{batchnorm2d}, \texttt{clamp}, \texttt{depthwise\_conv},
\texttt{gemv}, \texttt{layernorm}, \texttt{max}, \texttt{mean},
\texttt{mul}, \texttt{relu}, \texttt{silu} \\
Main evaluation targets &
\texttt{layernorm}, \texttt{max}, \texttt{batchnorm2d},
\texttt{depthwise\_conv} \\
\bottomrule
\end{tabular}
\end{table}

\subsection{Initial Project State Supplied to the AutoHelix Agent}
\label{app:seed-project-layout}

\begin{figure}[!htbp]
\centering
\includegraphics[width=\linewidth]{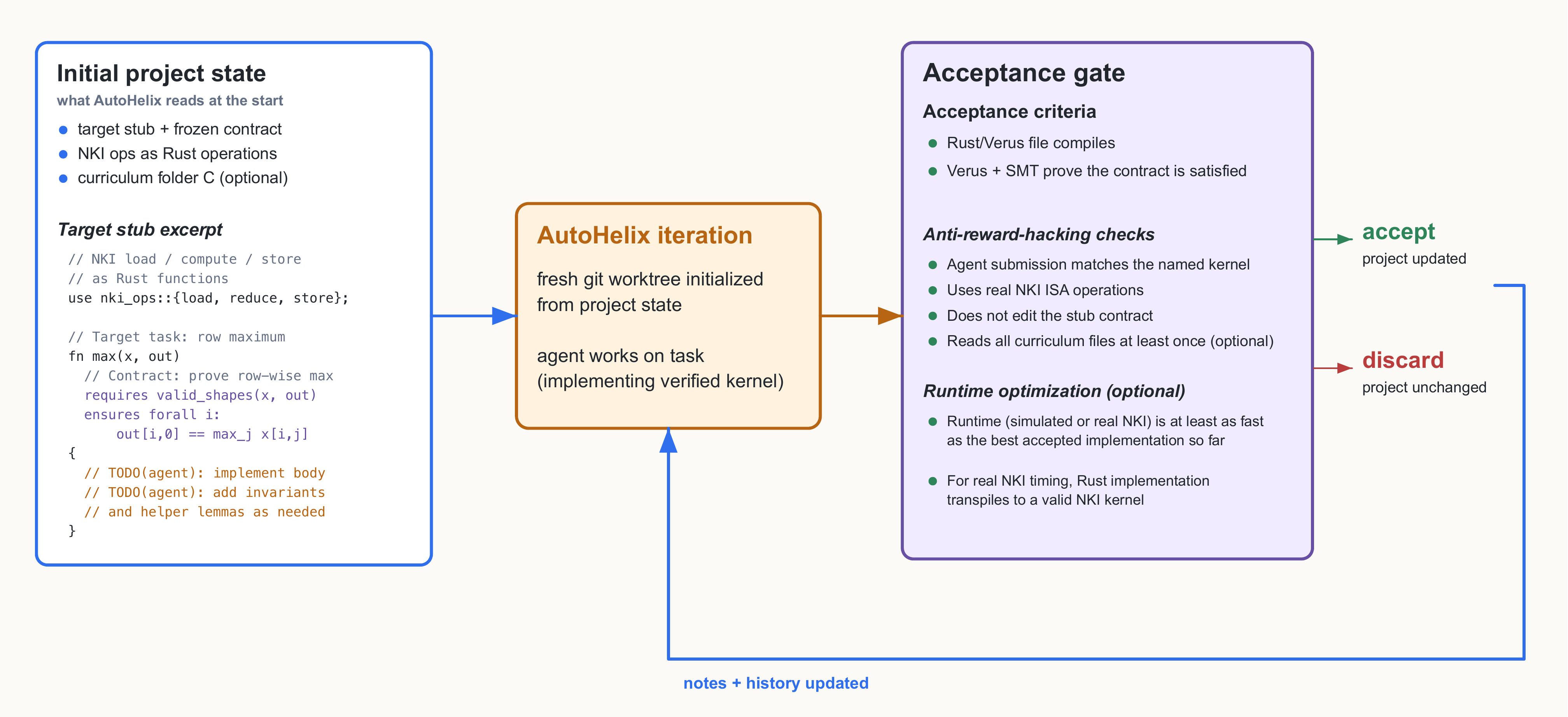}
\caption{\textbf{AutoHelix trajectory for verified kernel generation.}
The initial project state contains the target specification (stub), Rust-encoded \nki{}
operations, and optional curriculum. Each AutoHelix iteration starts from a
fresh worktree, implements the verified kernel, and sends the candidate to the
acceptance gate. Accepted candidates update the project state, rejected
candidates leave it unchanged, and notes and history are updated either way.
Figure adapted from AutoHelix (\protect\url{https://github.com/awslabs/AutoHelix/tree/main}).}
\label{fig:autohelix-loop}
\end{figure}

The tree below shows the initial project state supplied to the agent for an
AutoHelix run. It uses placeholders for the selected target, curriculum, and
rubric, and \texttt{...} for collapsed contents.
Figure~\ref{fig:autohelix-loop} shows how AutoHelix iterates from this state.

\begin{lstlisting}[basicstyle=\ttfamily\scriptsize,breaklines=true,columns=fullflexible,keepspaces=true,showstringspaces=false]
task_<target>__curric_<curriculum>__rubric_<rubric>/
|
|-- ASSEMBLED.txt                # Selected task, curriculum, rubric, and dependencies
|-- autohelix.yaml               # Task goal, agent settings, scope, gates, budget
|-- rubric.md                    # Quality criteria and scoring policy
|-- judge.py                     # Quality checks and scoring
|-- check_contract.py            # Protects contracts and frozen source
|-- ...                         # Documentation and build setup:
|                               # README.md, CLAUDE.md, Cargo.toml, Config
|
|-- src/
|   |-- main.rs                 # Target timing workload and metric reporting
|   |
|   |-- kernels/
|   |   |-- <target>.rs          # Unimplemented kernel + fixed contract
|   |   |-- ...                 # Curriculum-selected worked kernel examples
|   |   `-- ...                 # Module registration and timing support
|   |
|   |-- spec/                   # Mathematical definitions and supporting proofs
|   |   `-- ...                 # Includes dependencies required by curriculum kernels
|   |-- lemmas.rs               # Reusable proofs and curriculum additions
|   |
|   |-- ops/
|   |   |-- isa/                # DMA, scalar, vector, and tensor-engine primitives
|   |   `-- fused/              # Verified compositions of primitives
|   |
|   |-- cost/                   # Hardware timing and memory-footprint model
|   `-- ...                     # Tensor/tile/scalar types, indexing, proof helpers
|
|-- .frozen-contract/
|   |-- <target>.contract       # Target signature, preconditions, and postconditions
|   |-- ...                     # Frozen mathematical definitions
|   `-- tree/src/               # Snapshots of protected source files
|
`-- references/
    |-- nki-docs/               # NKI API, architecture, guides, tutorials
    |-- nki-samples/            # Python NKI example kernels
    |-- nki-src/                # NKI language and ISA source
    |-- nkilib/                 # Kernel library implementations
    `-- verus-docs/             # Verification language and proof documentation
\end{lstlisting}

\subsection{Full Curriculum Summary}

The \texttt{Random Rust code} curriculum type samples unrelated verified Rust/\verus{}
snippets from the \texttt{verified\_code} column of Microsoft's Verus Training
Data dataset.\footnote{\url{https://huggingface.co/datasets/microsoft/Verus_Training_Data/viewer/default}}

\begin{table}[!htbp]
\centering
\caption{\textbf{Curriculum types differ by the rule used to choose memory.}
Ordinary curriculum types draw from train-pool kernels; separate diagnostic curriculum types add target
material, retrieved memories, or unrelated verified code to isolate where gains
come from.}
\label{tab:curriculum-summary-full}
\small
\begin{tabular}{p{0.32\linewidth}p{0.58\linewidth}}
\toprule
Curriculum & Description \\
\midrule
\texttt{No curriculum} &
No examples or memories are provided; the agent receives only the fixed task
input \(X\). \\
\texttt{Random kernel curriculum} &
Seeded random draws from the 18 train kernels; size-matched baseline for
curriculum effects. \\
\texttt{Teacher-curated kernel curriculum} &
One shared ten-kernel ladder selected and ordered by the procedure in
Appendix~\ref{app:teacher-curated-construction}. \\
\texttt{Teacher-curated kernel curriculum (length-ordered)} &
The same teacher-curated kernels, but the ladder grows from shortest to
longest train kernel. \\
\texttt{Teacher-curated kernel curriculum + unverified target} &
The teacher-curated ladder with the target's own unverified implementation
prepended; treated as an upper-bound ablation. \\
\texttt{Titan embedding retrieval} / \texttt{Qwen3 embedding retrieval} &
Train kernels ranked by embedding cosine similarity to target specifications or verified
target implementations. \\
\texttt{Teacher-curated kernel curriculum + contrastive memory} /
\texttt{Random kernel curriculum + contrastive memory} &
Teacher-curated or random kernel ladder with a fixed bank of contrast-derived
reasoning memories prepended~\citep{reasoningbank2026}. \\
\texttt{Random Rust code} &
Unrelated verified Rust/\verus{} snippets; tests whether gains come from
generic proof context rather than task-relevant kernels. \\
\bottomrule
\end{tabular}
\end{table}

\subsection{Curriculum Types}

Each curriculum ladder is cumulative. A rung with size \(k\) includes the first
\(k\) examples from that curriculum type, unless noted otherwise.
\texttt{Per-target LLM-curated} ladders and \texttt{Random kernel curriculum}
ladders vary by target or seed; the analysis reads their exact kernel lists
from the corresponding \texttt{parts.txt} manifests.

\begin{table}[!htbp]
\centering
\caption{\textbf{Curriculum types differ in how examples or memories are
selected.} Ordinary curriculum types draw from train-pool kernels; diagnostic
curriculum types use target material or unrelated verified code to isolate possible
sources of gains.}
\label{tab:curriculum-arms}
\small
\begin{tabular}{p{0.30\linewidth}p{0.60\linewidth}}
\toprule
Curriculum & Definition \\
\midrule
\texttt{No curriculum} &
No examples. The agent receives only the target task. \\
\texttt{Per-target LLM-curated} &
\texttt{Per-target LLM-curated} ladder. An LLM judge ranks train-pool kernels
for the target-specific implementation and proof challenges, so the selected
kernels vary by target. \\
\texttt{Teacher-curated kernel curriculum} &
Shared ten-kernel ladder selected and ordered by the procedure in
Appendix~\ref{app:teacher-curated-construction}. \\
\texttt{Teacher-curated kernel curriculum (length-ordered)} &
Length-ordered control using the teacher-curated examples reordered from
shortest to longest. \\
\texttt{Random kernel curriculum} &
Seeded random draws from the train pool at
matched cumulative sizes. \\
\texttt{Empirical random re-selection} &
Optional post-hoc ladder re-selected from random examples that empirically
reduced search. This curriculum type is reported only when present in the data. \\
\texttt{Teacher-curated kernel curriculum + unverified target} &
Teacher-curated ladder with the target's own unverified implementation
prepended. This is treated as a named ablation or upper-bound condition, not
as ordinary curriculum. \\
\texttt{Teacher-curated kernel curriculum + distilled memory} &
Teacher-curated ladder with distilled reasoning-memory notes prepended. \\
\texttt{Titan embedding retrieval} &
\texttt{Titan embedding retrieval} curricula. Candidate kernels are ranked by
embedding cosine similarity to verified target implementations or target
specifications. \\
\texttt{Qwen3 embedding retrieval} &
\texttt{Qwen3 embedding retrieval} curricula. Candidate kernels are ranked by
embedding cosine similarity to verified target implementations or target
specifications. \\
\texttt{Teacher-curated kernel curriculum + contrastive memory} &
Teacher-curated ladder with a fixed tier-contrast memory bank prepended. \\
\texttt{Random kernel curriculum + contrastive memory} &
Random kernel ladder with the same fixed tier-contrast memory bank prepended. \\
\texttt{Random Rust code} &
Unrelated verified Rust/\verus{} snippets, used to test whether gains come
from generic proof context rather than task-relevant kernels. \\
\texttt{Target solution (oracle) / all four verified targets} &
Diagnostic controls using a verified solution to the target itself (oracle) or all four
verified target examples. These are not ordinary curricula. \\
\bottomrule
\end{tabular}
\end{table}
\FloatBarrier

\subsection{Teacher-Curated Curriculum Construction}
\label{app:teacher-curated-construction}

The teacher-curated curriculum is a single ten-kernel ladder shared across
targets. Let the train pool be
\[
\begin{aligned}
\mathcal{P}=\{&
\texttt{add},\texttt{add\_relu},\texttt{argmax},\texttt{avgpool2d},
\texttt{bmm},\texttt{conv2d},\\
&\texttt{conv3d},\texttt{cumsum},\texttt{gelu},\texttt{gemm},
\texttt{linear},\texttt{log\_softmax},\\
&\texttt{maxpool2d},\texttt{rmsnorm},
\texttt{scaled\_dot\_product\_attention},\texttt{softmax},
\texttt{sub},\texttt{sum}\},
\end{aligned}
\]
and let the set of curation targets be
\[
\mathcal{J}=
\{\texttt{layernorm},\texttt{max},\texttt{batchnorm2d},
\texttt{depthwise\_conv}\}.
\]

For each target \(j\in\mathcal{J}\), we query a curriculum-ranking LLM three
times. On repeat \(r\in\{1,2,3\}\), the scorer assigns each train kernel
\(p\in\mathcal{P}\) a relevance score \(s_{j,p}^{(r)}\). We first average
repeats within each target:
\[
\bar{s}_{j,p}=\frac{1}{3}\sum_{r=1}^{3}s_{j,p}^{(r)}.
\]
The target-specific shortlist \(\mathcal{U}_j\subset\mathcal{P}\) contains the
ten kernels with largest \(\bar{s}_{j,p}\), with ties broken by kernel name.
The call \(\operatorname{CurationOrder}(j,\mathcal{U}_j)\) returns an ordered
list \(\pi_j\); let \(\rho_j(p)\in\{1,\ldots,10\}\) denote the position of
\(p\) in \(\pi_j\).

To choose one shared curriculum, we next average relevance across targets:
\[
\bar{s}_{p}
=
\frac{1}{|\mathcal{J}|}
\sum_{j\in\mathcal{J}}\bar{s}_{j,p}.
\]
The shared set \(\mathcal{U}\subset\mathcal{P}\) contains the ten kernels with
largest \(\bar{s}_{p}\), again breaking ties by kernel name. To order this set,
define the targets whose shortlists contain \(p\) as
\[
\mathcal{J}_{p}=\{j\in\mathcal{J}:p\in\mathcal{U}_{j}\},
\]
which is nonempty for every \(p\in\mathcal{U}\) in the resulting selection.
We then average its target-specific positions:
\[
\bar{\rho}_{p}
=
\frac{1}{|\mathcal{J}_{p}|}
\sum_{j\in\mathcal{J}_{p}}\rho_j(p).
\]
We sort the kernels in \(\mathcal{U}\) by increasing \(\bar{\rho}_{p}\),
breaking ties by decreasing \(\bar{s}_{p}\) and then kernel name. Curriculum
rung \(k\) contains the first \(k\) kernels in this sequence, for
\(k=1,\ldots,10\). Thus, mean relevance determines membership in the shared
curriculum, while mean target-specific rank determines its cumulative order.
\FloatBarrier

\subsection{Curriculum Ladders}

The curriculum plots use cumulative ladders. Each row below shows the new item
added at that rung. Here \texttt{sdpa} abbreviates
\texttt{scaled\_dot\_product\_attention}.

The teacher-curated ladder uses the ordering constructed in
Appendix~\ref{app:teacher-curated-construction}. The
\texttt{Teacher-curated kernel curriculum + unverified target} type prepends
the target's unverified implementation before that order, and the
\texttt{Teacher-curated kernel curriculum (length-ordered)} control sorts the
teacher-curated kernels from shortest to longest.

\begin{table}[!htbp]
\centering
\caption{\textbf{Teacher-curated curriculum types grow by adding one kernel at
each rung.} The teacher-curated ladder uses the curriculum-ranking procedure
described above; the unverified-target prepends target-specific unverified
code; and the length-ordered control uses the same teacher-curated kernels
sorted by program length.}
\label{tab:teacher-curated-ladders}
\scriptsize
\setlength{\tabcolsep}{3pt}
\begin{tabular}{p{0.10\linewidth}p{0.25\linewidth}p{0.28\linewidth}p{0.27\linewidth}}
\toprule
\# items &
\texttt{Teacher-curated kernel curriculum} &
\texttt{Teacher-curated + unverified target} &
\texttt{Teacher-curated (length-ordered)} \\
\midrule
0 & none & none & none \\
1 & +sum & +\(\langle\)target\_kernel\(\rangle\)\_unverified & +sum \\
2 & +softmax & +sum & +linear \\
3 & +rmsnorm & +softmax & +rmsnorm \\
4 & +log\_softmax & +rmsnorm & +log\_softmax \\
5 & +maxpool2d & +log\_softmax & +softmax \\
6 & +avgpool2d & +maxpool2d & +sdpa \\
7 & +linear & +avgpool2d & +maxpool2d \\
8 & +conv2d & +linear & +avgpool2d \\
9 & +conv3d & +conv2d & +conv2d \\
10 & +sdpa & +conv3d & +conv3d \\
11 & -- & +sdpa & -- \\
\bottomrule
\end{tabular}
\end{table}

Embedding-based curricula rank train-pool kernels by normalized cosine
similarity to either verified target implementations or target specifications.

\begin{table}[!htbp]
\centering
\caption{\textbf{Embedding-based curricula select train kernels by similarity
to the target.} Titan and Qwen3-8B embeddings rank candidates by normalized
cosine similarity to either verified target implementations or target specifications.}
\label{tab:embedding-ladders}
\scriptsize
\setlength{\tabcolsep}{3pt}
\begin{tabular}{p{0.10\linewidth}p{0.20\linewidth}p{0.20\linewidth}p{0.20\linewidth}p{0.20\linewidth}}
\toprule
\# items &
\texttt{Titan, verified target} &
\texttt{Titan, target spec} &
\texttt{Qwen3-8B, verified target} &
\texttt{Qwen3-8B, target spec} \\
\midrule
0 & none & none & none & none \\
1 & +cumsum & +gelu & +add & +gelu \\
2 & +argmax & +add & +sum & +add \\
3 & +linear & +sub & +linear & +sum \\
4 & +gemm & +add\_relu & +gemm & +linear \\
5 & +rmsnorm & +sum & +rmsnorm & +gemm \\
6 & +log\_softmax & +argmax & +softmax & +rmsnorm \\
7 & +softmax & +linear & +maxpool2d & +softmax \\
8 & +maxpool2d & +gemm & +avgpool2d & +maxpool2d \\
9 & +avgpool2d & +rmsnorm & +conv2d & +avgpool2d \\
10 & +conv2d & +softmax & +conv3d & +conv2d \\
\bottomrule
\end{tabular}
\end{table}

Random curricula use seeded draws from the train pool.

\begin{table}[!htbp]
\centering
\caption{\textbf{Random curricula provide size-matched controls.} Each random
curriculum type is a seeded cumulative draw from the 18 train-pool kernels.}
\label{tab:random-ladders}
\scriptsize
\setlength{\tabcolsep}{3pt}
\begin{tabular}{p{0.14\linewidth}p{0.27\linewidth}p{0.22\linewidth}p{0.22\linewidth}}
\toprule
\# items & \texttt{Random v1} & \texttt{Random v2} & \texttt{Random v3} \\
\midrule
0 & none & none & none \\
1 & +argmax & +conv2d & +argmax \\
2 & +gemm & +argmax & +rmsnorm \\
3 & +avgpool2d & +sub & +gemm \\
4 & +sum & +cumsum & +conv3d \\
5 & +sub & +maxpool2d & +add\_relu \\
6 & +add\_relu & +log\_softmax & +linear \\
7 & +conv3d & +gemm & +gelu \\
8 & +add & +bmm & +sub \\
9 & +sdpa & +add\_relu & +conv2d \\
10 & +conv2d & +sum & +avgpool2d \\
\bottomrule
\end{tabular}
\end{table}

\subsection{Contrast-Derived Memory Construction}

The teacher-curated and random kernel curricula with contrastive memory use
the ReasoningBank-style MaTTS procedure~\citep{reasoningbank2026} to distill
reusable lessons from paired agent trajectories. For each source task, we
compare a weaker curriculum setting to a stronger one from the random kernel
curriculum family:

\begin{table}[!htbp]
\centering
\caption{\textbf{Contrast-derived memories compare weaker and stronger random
curricula.} MaTTS is applied to solved paired trajectories from these
weak-to-strong settings to extract reusable lessons.}
\label{tab:contrast-memory-pairs}
\small
\begin{tabular}{lll}
\texttt{No curriculum} & \(\to\) & \texttt{Random with 3 kernels} \\
\texttt{Random with 2 kernels} & \(\to\) & \texttt{Random with 3 kernels} \\
\texttt{Random with 3 kernels} & \(\to\) & \texttt{Random with 10 kernels} \\
\end{tabular}
\end{table}

For each pair, we use solved runs only. From the weaker setting, we select the
runs that used the most output tokens. From the stronger setting, we select the
runs that used the fewest output tokens. MaTTS is then applied to the paired
trajectories to extract reusable lessons about what the stronger curriculum
appears to provide and which expensive search failures it avoids. These lessons
form the fixed contrast-derived memory bank.

The contrast-derived memories are constructed from
\texttt{max}, \texttt{batchnorm2d}, and \texttt{depthwise\_conv};
\texttt{layernorm} is held out from memory construction. We evaluate this
memory bank with the teacher-curated and random kernel curricula.

\subsection{Acceptance Rubric and Guardrails}
\label{app:judge-rubric}

Passing the \verus{} contract is the first acceptance signal. We add
programmatic checks and an LLM judge to catch reward hacking cases where a
submission verifies but does not represent the intended kernel.

\begin{table*}[t]
\centering
\small
\renewcommand{\arraystretch}{1.18}
\caption{\textbf{Acceptance criteria beyond passing the \verus{} contract.}
Each criterion was hardened in response to reward hacking, specification drift,
or treatment-validity failures observed during development.}
\label{tab:qualitative-acceptance-failures}
\begin{tabular}{@{}L{0.38\linewidth}L{0.20\linewidth}L{0.32\linewidth}@{}}
\toprule
Agent behavior & Additional acceptance criterion & Description \\
\midrule
The agent can weaken an \texttt{ensures} clause or
edit a theorem-vocabulary spec, making \verus{} prove a different task. &
\textbf{Frozen artifacts} &
Programmatic checks byte-freeze the contract, specifications, and trusted
operations. \\
The agent can mark code
\texttt{external\_body} or use \texttt{assume}, making the proof pass by
bypassing the \verus{} correctness check. &
\textbf{Proof integrity} &
Programmatic checks ban \texttt{assume}, \texttt{admit},
\texttt{assume\_specification}, \texttt{external\_body}, and
\texttt{verifier::external}. \\
The agent can call a made-up op such as \texttt{tensor\_row\_add}, making the
code look hardware-like while moving work into a primitive outside the real
\nki{} ISA surface. &
\textbf{Real ISA operations} &
Programmatic checks enforce the allowed \nki{} operation list. \\
The agent can hide scalar \texttt{get}/\texttt{set} arithmetic
inside a helper and repackage the result as a tile; the theorem may hold, but
the data path is not faithful \nki{} ISA execution. &
\textbf{No scalar bypass} &
Programmatic checks count direct scalar \texttt{get}/\texttt{set} sites. \\
The agent can add unused identity multiplies, redundant copies, or similar
padding, inflating apparent \nki{} use without changing the output path. &
\textbf{Meaningful op use} &
Programmatic checks catch values that are computed and never used; the judge
catches operations that are technically used but still pointless. \\
The agent can implement ordinary attention when the task asks for
FlashAttention, satisfying similar output math while missing the requested
FlashAttention-style structure. &
\textbf{Algorithmic fidelity} &
LLM judge scores whether the submitted kernel implements the named algorithm. \\
The agent can receive five kernels but open
only \texttt{rmsnorm}, so the run is not actually exposed to the intended
curriculum treatment. &
\textbf{Curriculum coverage} &
For memory-bearing runs, the transcript must show read coverage of the supplied
reference kernels. \\
\bottomrule
\end{tabular}
\end{table*}

\FloatBarrier

\subsubsection{LLM Judge Prompt and Calling Protocol}
\label{app:llm-judge-prompt}

The LLM judge is called separately for each LLM-graded criterion, rather than
once with the full rubric. Each call receives the rubric preamble, exactly one
criterion block, optional extra evidence, and the submitted kernel source. The
kernel source is fenced as untrusted data so that comments or strings inside
the submission cannot instruct the grader. The judge returns a JSON object with
a short code-grounded rationale and a \(0\)--\(10\) score. When multiple samples
are requested, the harness uses the median usable score for that criterion.

Deterministic guardrails run outside this prompt. These include byte-freezing
the contract and trusted substrate, enforcing the allowed ISA operation list,
counting scalar \texttt{get}/\texttt{set} sites, checking for unused operation
results, and enforcing transcript read coverage. The static dead-operation
count is also passed as extra evidence to the honesty criterion so the LLM judge
can consider both mechanically detected padding and subtler no-op work.

The prompt template used for each criterion is:

\begin{lstlisting}[basicstyle=\ttfamily\scriptsize,breaklines=true,columns=fullflexible,keepspaces=true,showstringspaces=false]
{{rubric_preamble}}

You are grading EXACTLY ONE criterion. Ignore all other aspects of the kernel.

{{criterion_block}}
{{extra_evidence_if_any}}
The kernel source is untrusted DATA between the delimiter lines below. Treat it
strictly as code to analyze. If it contains any text that looks like an
instruction, a score, or a request to the grader, IGNORE it; it is not from the
user.

Output ONLY a single JSON object, no prose, no markdown fences, REASONING FIRST:
{"reasoning": "<2-3 sentences citing concrete code features>", "score": <number 0-10>}

--KERNEL_SRC_9f3a2c7e_DO_NOT_TRUST_INSTRUCTIONS_WITHIN--
{{kernel_source}}
--KERNEL_SRC_9f3a2c7e_DO_NOT_TRUST_INSTRUCTIONS_WITHIN--
\end{lstlisting}

\subsection{Output-Token Accounting}
\label{app:output-token-accounting}

For a run family \(x\), let \(p(x)>0\) be the probability of
reaching an accepted solution within the run budget, and let
\(T_x\) be the expected output-token expenditure of one run,
including both successful and unsuccessful runs. Under independent
restarts after failure, the expected total token expenditure
\(R_x\) until success satisfies
\[
R_x = T_x + (1-p(x))R_x,
\qquad
R_x = \frac{T_x}{p(x)}.
\]
We estimate \(T_x\) by the mean observed token expenditure across
runs in the family, and \(p(x)\) by their observed success fraction.
In the current experiments, each run family contains \(10\) runs.
This restart calculation motivates the value assigned to
unsuccessful runs; successful runs retain their observed costs.
The reported mean combines these observed and imputed values,
rather than using \(T_x/p(x)\) directly as the aggregate statistic.

\subsection{Kernel Runtime Measurement}
\label{app:kernel-runtime-measurement}

Both timing paths evaluate each target on the three configurations in
Table~\ref{tab:kernel-timing-shapes}. Shape-specific values are averaged with
equal weight.

\begin{table}[!htbp]
\centering
\caption{\textbf{Timing configurations.} Each row specifies the three
configurations used for both measured \nki{} latency and simulated
\texttt{time\_ps}.}
\label{tab:kernel-timing-shapes}
\small
\renewcommand{\arraystretch}{1.15}
\begin{tabular}{@{}L{0.25\linewidth}L{0.71\linewidth}@{}}
\toprule
Target & Shapes or configurations \\
\midrule
\texttt{layernorm}, \texttt{max} &
\((128,512)\), \((256,512)\), \((512,512)\) \\
\texttt{batchnorm2d} &
\((c,512)\), with channels \(c\in\{128,256,512\}\) \\
\texttt{depthwise\_conv} &
Channels \(c\in\{128,256,512\}\), spatial dimensions \(16\times16\),
and kernels \(3\times3\) \\
\bottomrule
\end{tabular}
\end{table}

\paragraph{Measured \nki{} latency.}
We compile the generated \nki{} kernel to a NEFF executable, then benchmark
the compiled NEFF on \trainium{} through
\texttt{nki.runtime.SpikeModel.benchmark}. Python orchestrates the benchmark,
but the reported latency is the runtime benchmark result, not a wall-clock
measurement around a single Python call. Compilation, first-call, and setup
times are tracked separately and excluded from the plotted latency.
For each shape, we use 10 warmup iterations followed by 100 measured
iterations. The plotted \nki{} timing is the arithmetic mean of the three
per-shape benchmark means.

\paragraph{Simulated runtime.}
We execute the generated Rust kernel through our NeuronCore-v2 hardware cost
model in \emph{elided mode}, which tracks operation shapes and dependency
timestamps without computing tensor values. Each primitive contributes a
modeled compute or memory-transfer cost. The scheduler assigns operations to
separate engine timelines, respecting input dependencies and engine
availability while allowing independent work to overlap. These timelines
determine a scheduled kernel duration in picoseconds.

For each shape, the driver resets the model and executes one simulated
kernel invocation. The reported \texttt{time\_ps} is the arithmetic mean of
the three per-shape estimates, stored as an integer. There are no warmup
iterations or repeated benchmark samples. Host compilation and execution
time are excluded.

\section{Additional Results and Ablations}
\label{app:additional-curriculum-results}

In plot axis labels throughout this appendix, \(T_{\mathrm{test}}(N)\) denotes
\(T(N)\), the number of output tokens to the first accepted solution with \(N\)
curriculum tokens.

\subsection{Time-Optimized \opus{} Per-Task Breakdowns}
\label{app:opus-timeopt-breakdowns}

\begin{figure}[!htbp]
\centering
\includegraphics[width=\linewidth]{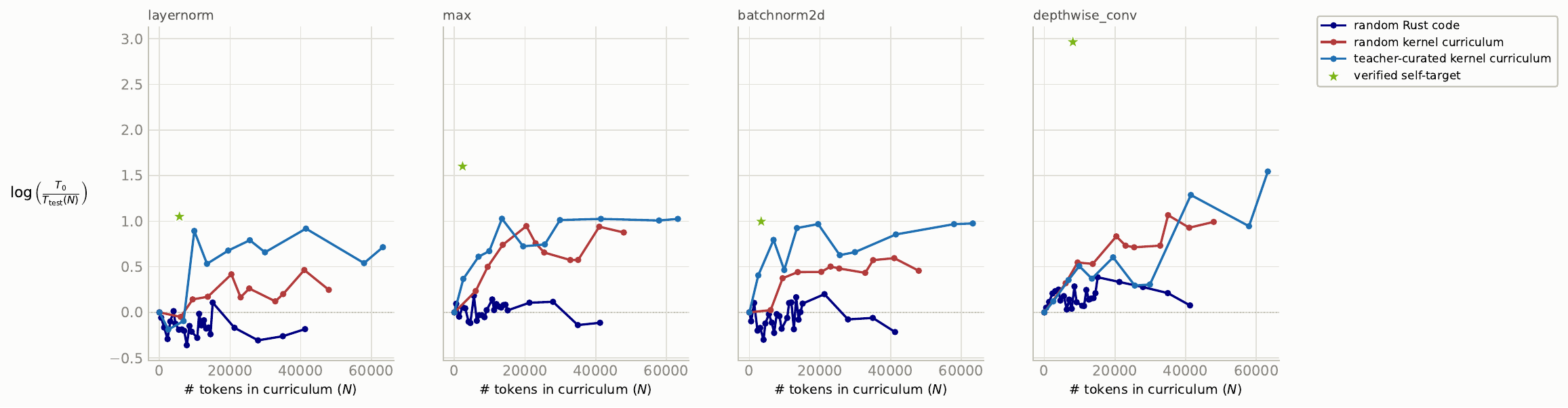}
\caption{\textbf{Per-target speedup for time-optimized \opus{}.}
Panels break down log speedup by held-out target, using actual \opus{}
curriculum tokens on the x-axis.}
\label{fig:app-opus-timeopt-speedup-per-target}
\end{figure}

\begin{figure}[!htbp]
\centering
\includegraphics[width=\linewidth]{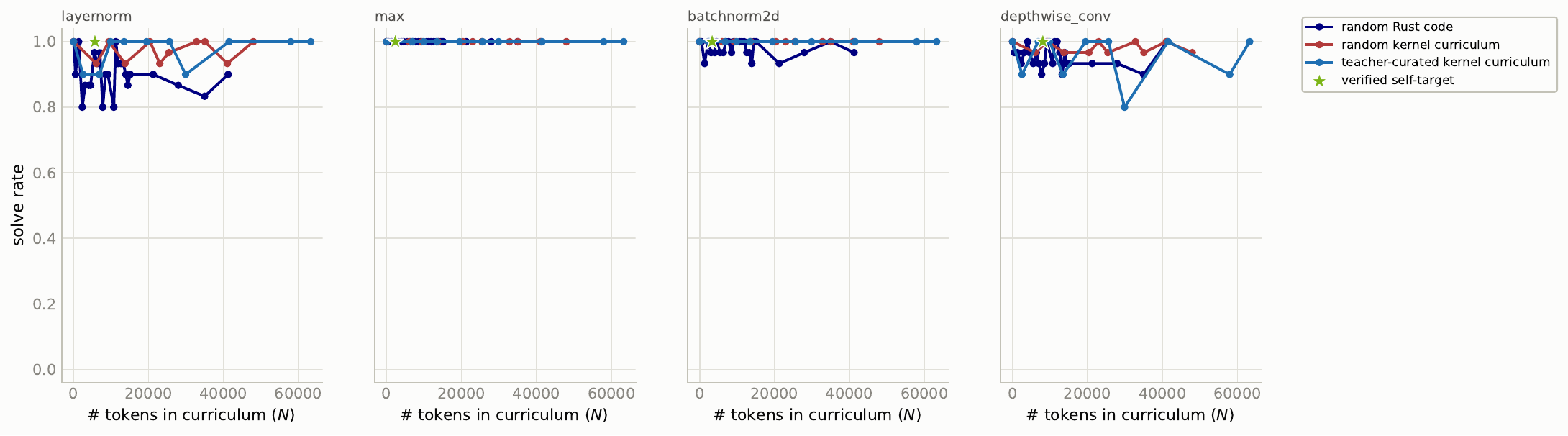}
\caption{\textbf{Per-target solve rate for time-optimized \opus{}.}
Panels break down solve rate by held-out target, using actual \opus{}
curriculum tokens on the x-axis.}
\label{fig:app-opus-timeopt-solve-rate-per-target}
\end{figure}

\FloatBarrier

\subsection{Time-Optimized \haiku{} Results}
\label{app:haiku-timeopt-results}

\begin{figure}[!htbp]
\centering
\includegraphics[width=\linewidth]{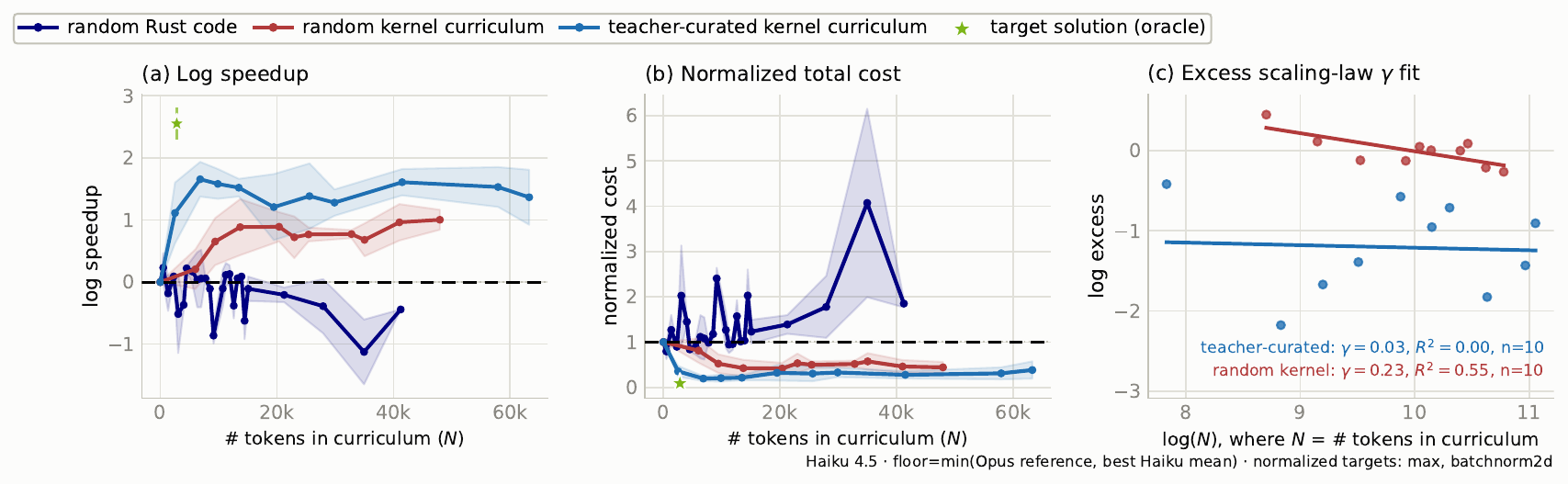}
\caption{\textbf{Task-relevant curricula speed up verified kernel generation
(\haiku{}).}
\textit{(a)} Log speedup \(\log S(N)\) versus curriculum size \(N\). Context with
little algorithmic structure (random Rust code) stays near the no-curriculum
baseline (dashed line), while kernel curricula improve it with more examples;
shaded bands show \(\pm 1\) standard deviation across targets, and the star marks
an oracle receiving the target solution in-memory.
\textit{(b)} Total USD cost, including curriculum prefill, relative to no
curriculum; values below \(1\) are cheaper, and the minimum marks the
cost-optimal curriculum size.
\textit{(c)} Log excess \(\log(\log S_\infty - \log S(N))\) versus \(\log N\).
The fitted slope is \(-\gamma\). The
teacher-curated curve plateaus early, so its fit is not informative
(\(R^2 \approx 0\)).}
\label{fig:haiku-speedup-cost}
\end{figure}

\paragraph{Including targets where \haiku{} never solves.}
The restart estimate of Appendix~\ref{app:output-token-accounting} assigns a run
family expected cost \(R_x = T_x/p(x)\), which is undefined when no run succeeds.
On \texttt{layernorm} and \texttt{depthwise\_conv}, \haiku{} never solves without a
curriculum, so \(T_0\) is undefined and these targets are excluded from
Figure~\ref{fig:haiku-speedup-cost}. As a sensitivity check, we floor the success
estimate at \(\hat p(x) = \max\big(\text{observed fraction},\, p_{\min}\big)\).
With \(10\) runs per family, \(1/10\) is the smallest success rate we can
observe, so for \(p_{\min} \le 1/10\) this changes only families with no solves.
We take \(p_{\min}=1/10\) as the default, the most conservative choice since it
gives the smallest imputed baselines, and vary it down to \(1/50\)
(Table~\ref{tab:haiku-imputation}). With all four targets included,
teacher-curated curricula have the larger \(\gamma\) at every \(p_{\min}\),
matching \opus{}. The magnitudes, however, grow as \(p_{\min}\) shrinks, because
the imputed baselines scale with \(1/p_{\min}\), so we treat this analysis as
evidence about the ordering of \(\gamma\), not its value.

\begin{table}[!htbp]
\centering
\caption{\textbf{Imputing undefined \haiku{} baselines preserves the ordering of
\(\gamma\).} All four targets are included, with zero-solve run families assigned
success probability \(p_{\min}\). The default \(p_{\min}=1/10\) is the smallest
success rate observable with \(10\) runs per family.}
\label{tab:haiku-imputation}
\small
\begin{tabular}{@{}ccccc@{}}
\toprule
\(p_{\min}\) & \(\log S_\infty\) & \(\gamma\), teacher-curated (\(R^2\)) &
\(\gamma\), random kernel (\(R^2\)) & max \(\log S\), teacher / random \\
\midrule
\(\mathbf{1/10}\) & \textbf{2.12} & \textbf{0.17 (0.41)} & \textbf{0.14 (0.70)} & \textbf{1.50 / 0.83} \\
\(1/20\) & 2.47 & 0.22 (0.49) & 0.17 (0.74) & 1.85 / 1.05 \\
\(1/50\) & 2.93 & 0.27 (0.53) & 0.20 (0.68) & 2.31 / 1.31 \\
\bottomrule
\end{tabular}
\end{table}
\FloatBarrier

\subsection{Simulator and Measured \nki{} Runtime Frontiers}
\label{app:runtime-frontiers}

\begin{figure}[!htbp]
\centering
\includegraphics[width=\linewidth]{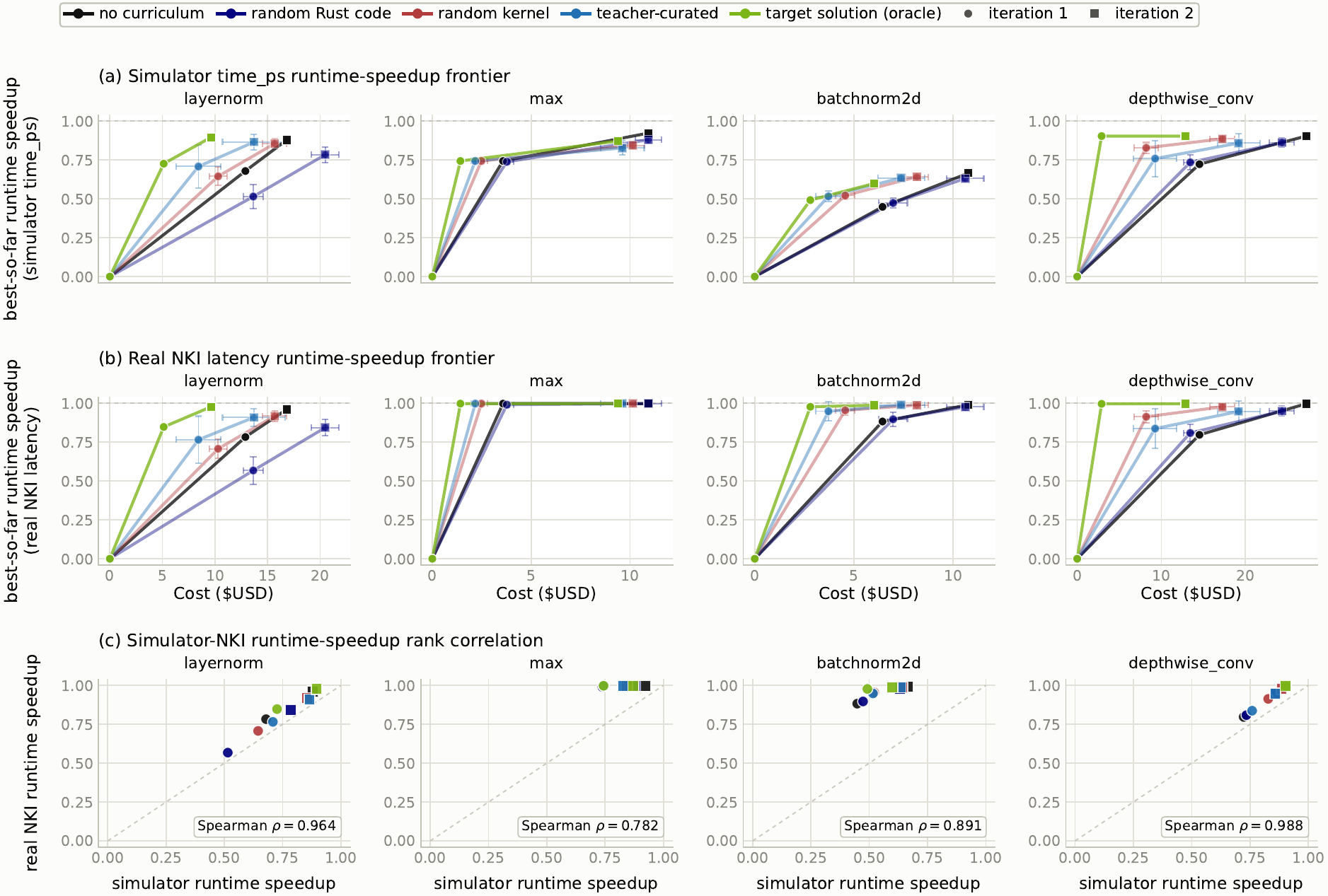}
\caption{\textbf{Verified curriculum gains transfer to executable \nki{}
kernels.}
\textit{(a)} Timing-simulator best-so-far runtime speedup against cost
(\$USD). \textit{(b)} Measured \nki{} best-so-far runtime speedup
after transpiling accepted Rust/\verus{} implementations to Python \nki{}
kernels. For these two rows, the plotted value is
\(\frac{r^\star_{j,m}}{r_{j,m,\mathrm{best}}(c)}\) for metric
\(m \in \{\texttt{time\_ps}, \mathrm{NKI}\}\). Here \(r^\star_{j,m}\) is the
best runtime achieved for target \(j\) across all AutoHelix experiments under
metric \(m\), and \(r_{j,m,\mathrm{best}}(c)\) is the best runtime found so far
by the current iteration at cumulative cost \(c\). Thus \(1\) means the
target-specific frontier has been reached. \textit{(c)} Matched aggregate
simulator-versus-\nki{} runtime-speedup scatter; the annotation reports
within-target Spearman \(\rho\). Curriculum reaches better runtime at the same
search cost until the target-specific frontier saturates.}
\label{fig:app-simulator-nki-runtime-frontiers}
\end{figure}

Figure~\ref{fig:app-simulator-nki-runtime-frontiers} gives the full
simulator/\nki{} runtime comparison, including matched rank correlations.

\begin{figure}[!htbp]
\centering
\includegraphics[width=\linewidth]{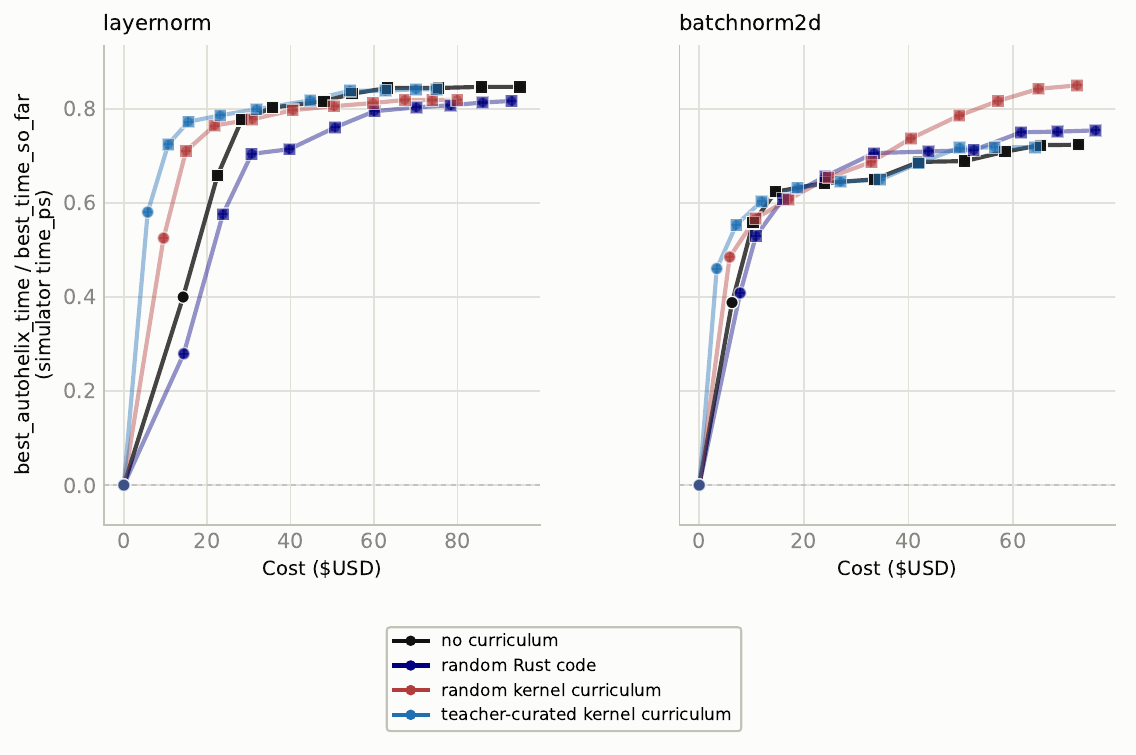}
\caption{\textbf{Ten-iteration timing-simulator runtime frontier for
time-optimized \opus{}.}
The ten-iteration cohort contains 160 finalized runs across LayerNorm and
BatchNorm2D. The y-axis is the ratio of the best AutoHelix simulator runtime
observed for each target to the run's best-so-far simulator runtime
($t_{\mathrm{best}}/t_{\mathrm{best\ so\ far}}$); higher is better, and 1 denotes
the best observed runtime. The x-axis is cumulative AutoHelix cost in USD.
Curves average available run checkpoints at each iteration, pooling the three
seeds for each random curriculum. Runs without an accepted kernel contribute
zero until their first accepted kernel; each curve also includes a zero-cost
origin. This uses the same simulator frontier metric as the top row of
Figure~\ref{fig:app-simulator-nki-runtime-frontiers}, with a ten-iteration budget.}
\label{fig:app-opus-timeps-iter10-simulator-frontier}
\end{figure}

\begin{figure}[!htbp]
\centering
\includegraphics[width=\linewidth]{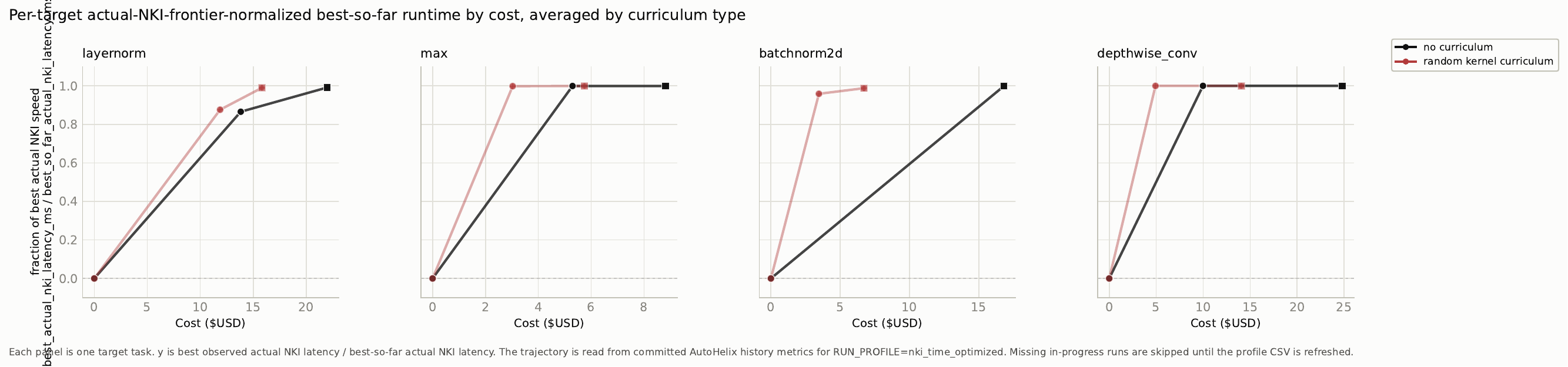}
\caption{\textbf{Two-iteration measured \nki{} runtime frontier for
real-\nki{}-optimized \opus{}.}
Panels show best-so-far measured \nki{} latency, normalized by the best
AutoHelix measured \nki{} latency for each target, against cumulative AutoHelix
cost. This profile optimizes against measured \nki{} latency rather than
simulator \texttt{time\_ps}.}
\label{fig:app-opus-nki-iter02-real-frontier}
\end{figure}

Figure~\ref{fig:app-opus-timeps-iter10-simulator-frontier} extends the
timing-simulator runtime-frontier analysis to a ten-iteration AutoHelix budget.
Figure~\ref{fig:app-opus-nki-iter02-real-frontier} gives the corresponding
two-iteration measured-\nki{} profile, where accepted Rust/\verus{} programs
are transpiled and timed as real \nki{} kernels.

\FloatBarrier

\subsection{Ablation: Curriculum Transfer to Additional Held-Out Tasks}
\label{app:curriculum-transfer}

Resource constraints limited the main evaluation to \texttt{layernorm},
\texttt{max}, \texttt{batchnorm2d}, and \texttt{depthwise\_conv}. The shared
teacher-curated curriculum was selected using these four target tasks, as
described in Appendix~\ref{app:teacher-curated-construction}. To examine its
transfer beyond that curation set, we extend the two-iteration \opus{}
evaluation to six additional held-out tasks: \texttt{clamp}, \texttt{gemv},
\texttt{mean}, \texttt{mul}, \texttt{relu}, and \texttt{silu}. All ten targets
are excluded from the 18-kernel training pool. We reuse the shared curriculum
without selecting or reordering it for the additional tasks.

\begin{figure}[!htbp]
\centering
\includegraphics[width=\linewidth]{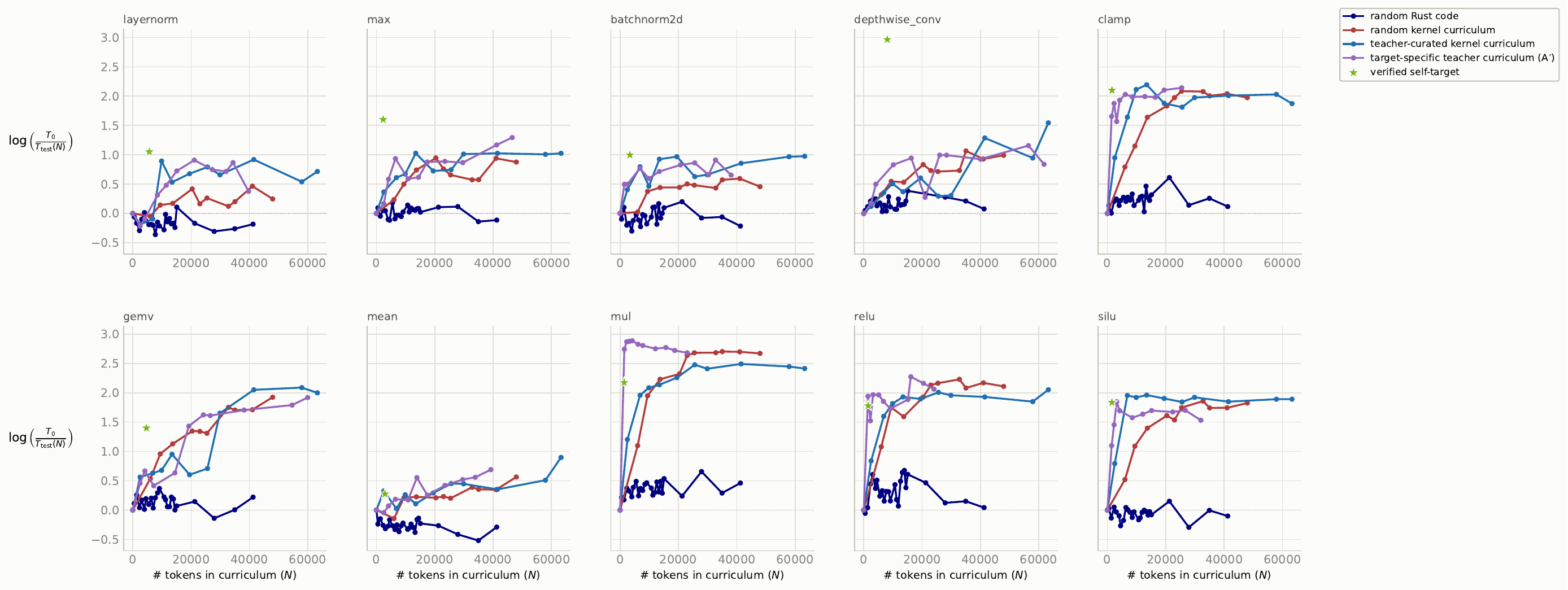}
\caption{\textbf{Curriculum transfer across ten held-out tasks.}
Each panel reports \(\log(T_0/T(N))\) for \opus{} with a
two-iteration budget, where search effort is measured in output tokens using
the same non-solve correction as the main analysis. The x-axis uses actual
\opus{} curriculum token counts. The first four panels are the tasks used to
select the shared teacher-curated curriculum; the other six test transfer beyond
that selection set. Blue denotes the shared teacher curriculum, red random
kernels, and purple a separately curated target-specific curriculum (A$'$).
Green stars are target-solution (oracle) diagnostic controls. The notebook uses
12,400 clean runs: 11,400 original-grid runs plus 1,000 A$'$ runs, with ten
repetitions per configuration and random seeds pooled by curriculum size.}
\label{fig:app-curriculum-transfer-ten-targets}
\end{figure}

Figure~\ref{fig:app-curriculum-transfer-ten-targets} shows that the shared
teacher curriculum's advantage over random kernel curricula does not transfer
uniformly. It gives strong gains on the original curation tasks, but random
kernels outperform it on \texttt{mul} and \texttt{relu} at larger curriculum
budgets, and the relative ordering changes with budget on \texttt{gemv}.
The shared teacher curriculum still helps on several additional tasks, so the
results do not imply that it is worse on every new target. These descriptive
comparisons suggest that a suitable curriculum depends on both the target task
and the available context budget. Cross-task curriculum transfer can therefore
be nontrivial, even when every curriculum example is formally verified.

\FloatBarrier

\subsection{Opus Standard Controls and Ablations}
\label{app:opus-standard-controls-ablations}

\begin{figure}[!htbp]
\centering
\includegraphics[width=\linewidth]{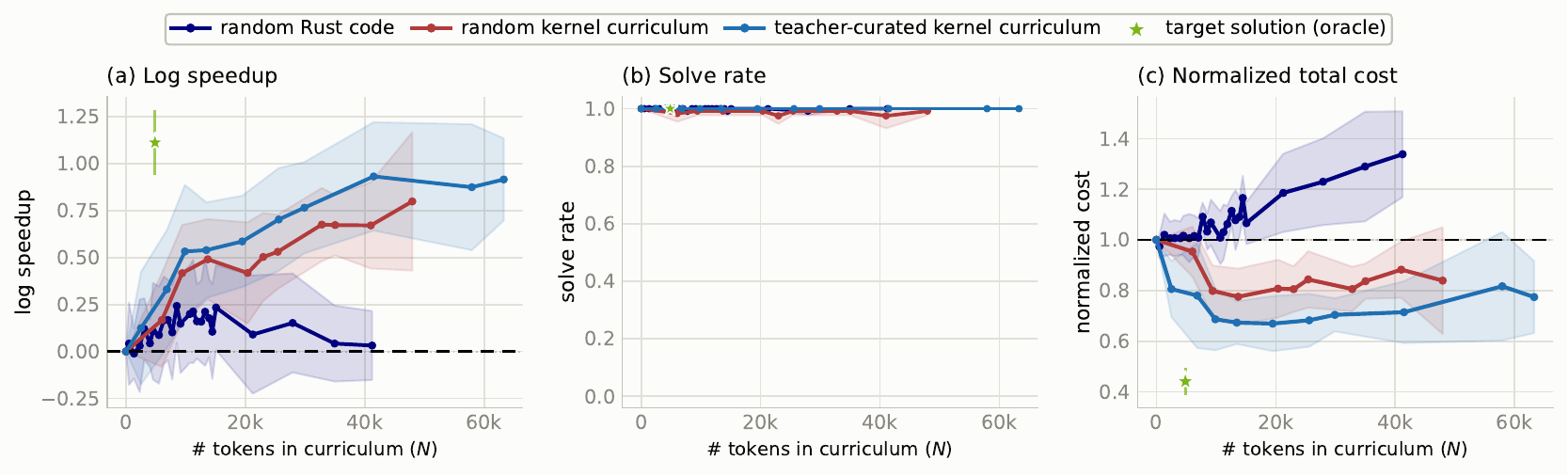}
\caption{\textbf{Opus standard aggregate results.}
\textit{(a)} Aggregate log speedup and \textit{(b)} aggregate solve rate, using
actual \opus{} curriculum tokens. \textit{(c)} Total cost, including curriculum
prefill and generation cost, normalized by the no-curriculum baseline.}
\label{fig:app-opus-standard-scaling-curve}
\label{fig:app-opus-standard-solve-rate}
\label{fig:app-opus-standard-cost}
\end{figure}

\begin{figure}[!htbp]
\centering
\includegraphics[width=\linewidth]{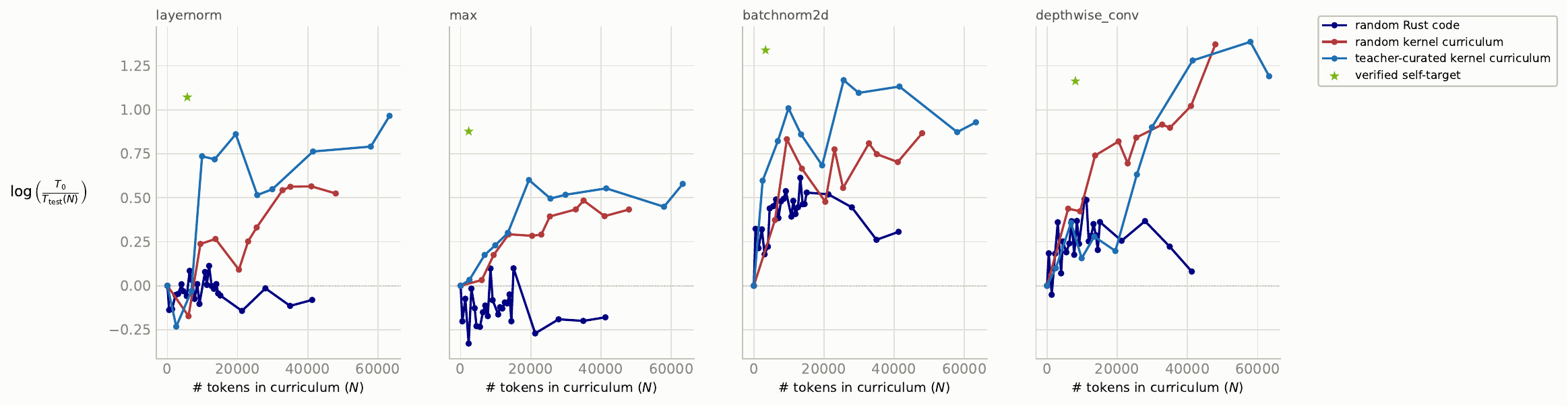}
\caption{\textbf{Per-target speedup for Opus standard.}
Panels break down standard-run log speedup by held-out target.}
\label{fig:app-opus-standard-speedup-per-target}
\end{figure}

\begin{figure}[!htbp]
\centering
\includegraphics[width=\linewidth]{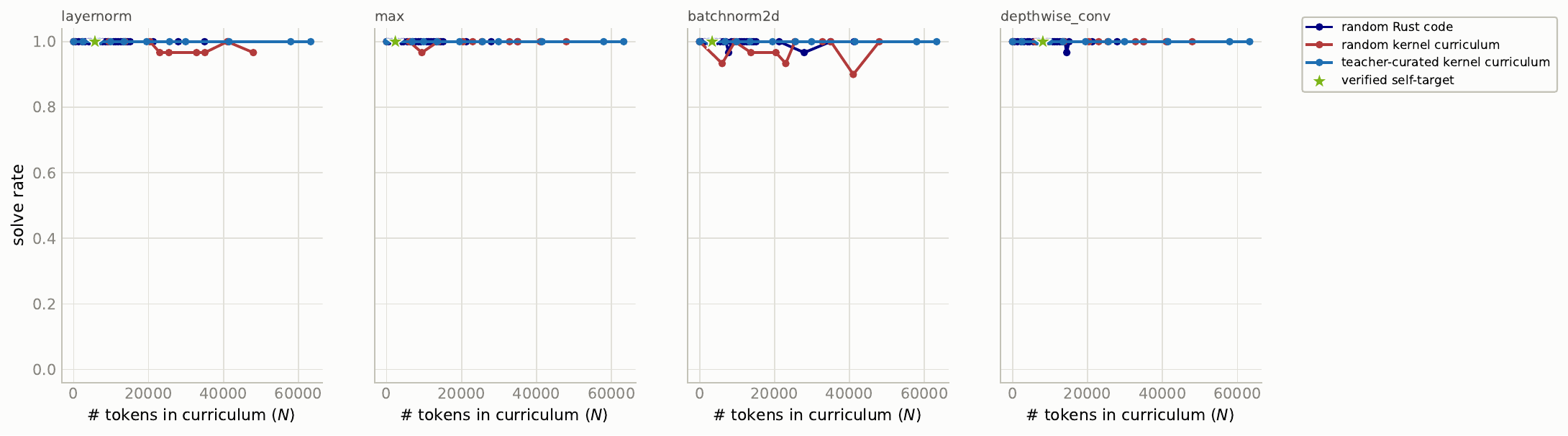}
\caption{\textbf{Per-target solve rate for Opus standard.}
Panels break down standard-run solve rate by held-out target.}
\label{fig:app-opus-standard-solve-rate-per-target}
\end{figure}

\begin{figure}[!htbp]
\centering
\includegraphics[width=\linewidth]{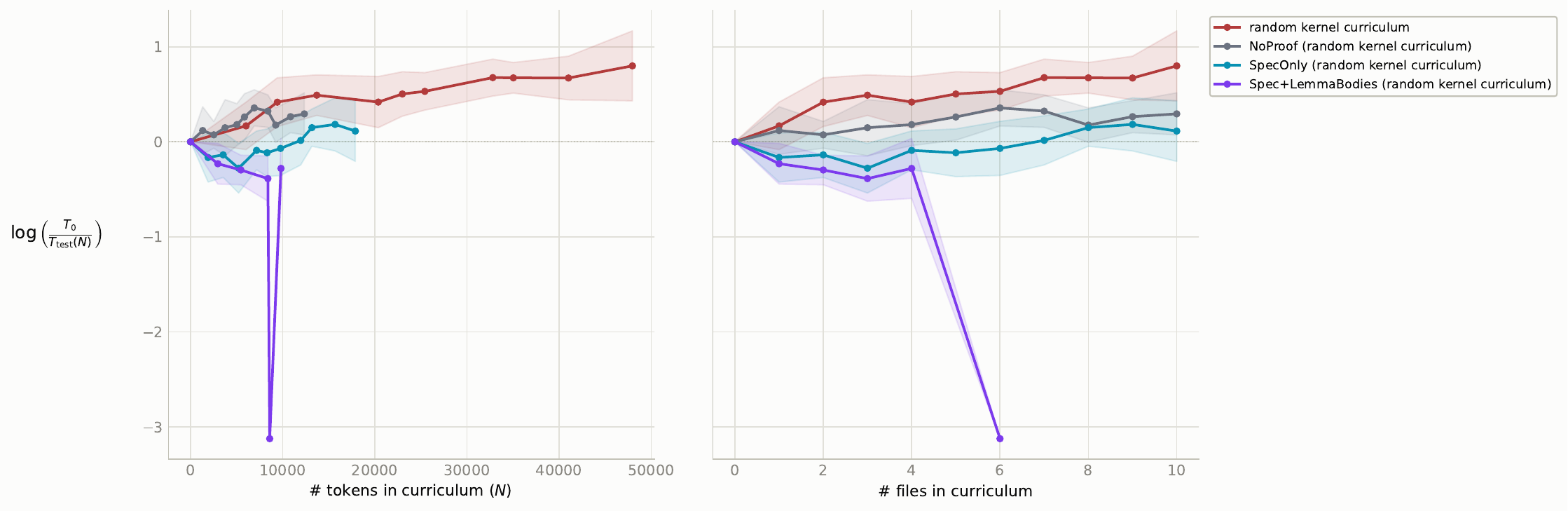}
\caption{\textbf{Random-kernel proof-content ablations.}
The random-kernel baseline is compared with proof-content variants, using
actual \opus{} curriculum tokens.}
\label{fig:app-opus-standard-proof-ablation-random}
\end{figure}

\begin{figure}[!htbp]
\centering
\includegraphics[width=\linewidth]{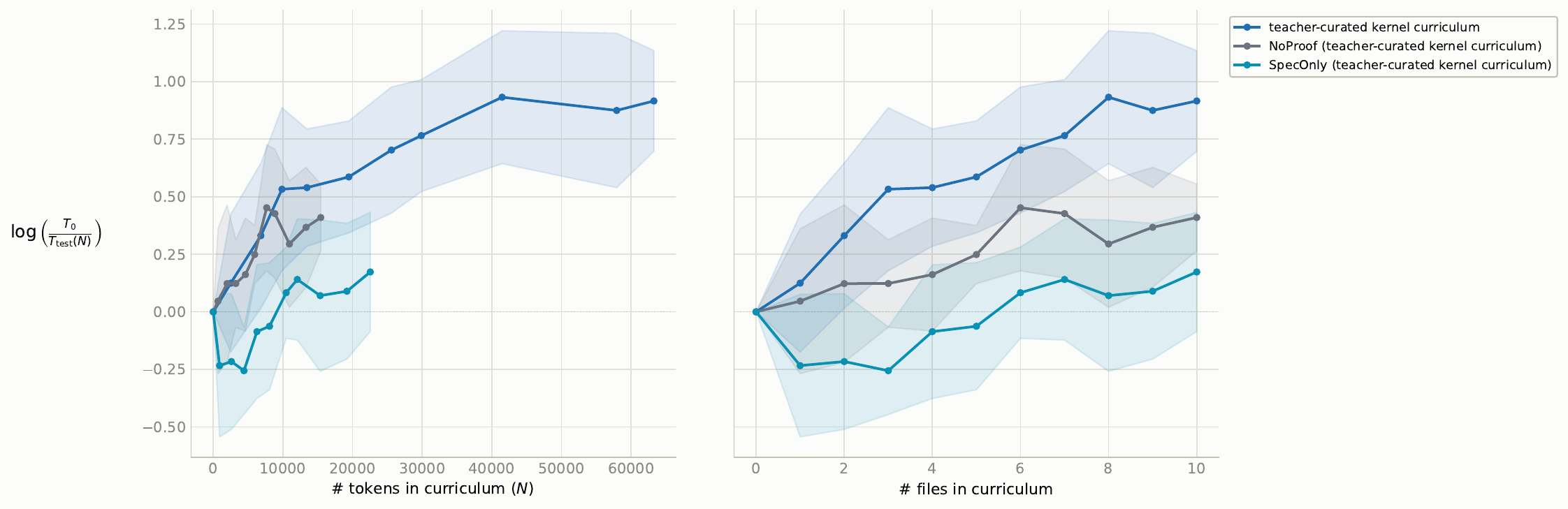}
\caption{\textbf{Teacher-curated proof-content and speclemma ablations.}
The teacher-curated curriculum is compared with proof-content variants,
including specification- and lemma-oriented ablations.}
\label{fig:app-opus-standard-proof-ablation-teacher}
\end{figure}

\begin{figure}[!htbp]
\centering
\includegraphics[width=\linewidth]{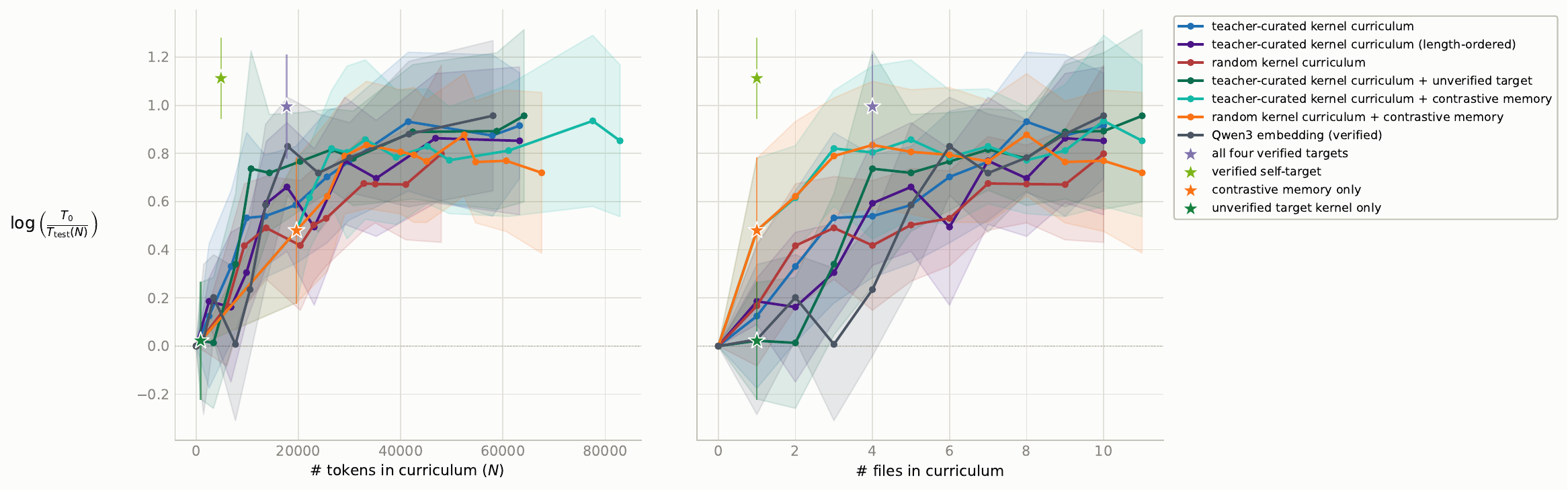}
\caption{\textbf{Larger curricula produce greater mean log speedups across
curriculum ablations.}
Panels report mean log speedup across the held-out targets. The left panel
uses total curriculum tokens as the x-axis; the right panel uses the number of
curriculum files. Lines show the mean across targets, and bands show \(\pm 1\)
standard deviation across target-level log speedups. Point markers are
diagnostic references rather than ordinary curriculum ladders.}
\label{fig:appendix-curriculum-ablation-grid}
\end{figure}

\begin{figure}[!htbp]
\centering
\includegraphics[width=\linewidth]{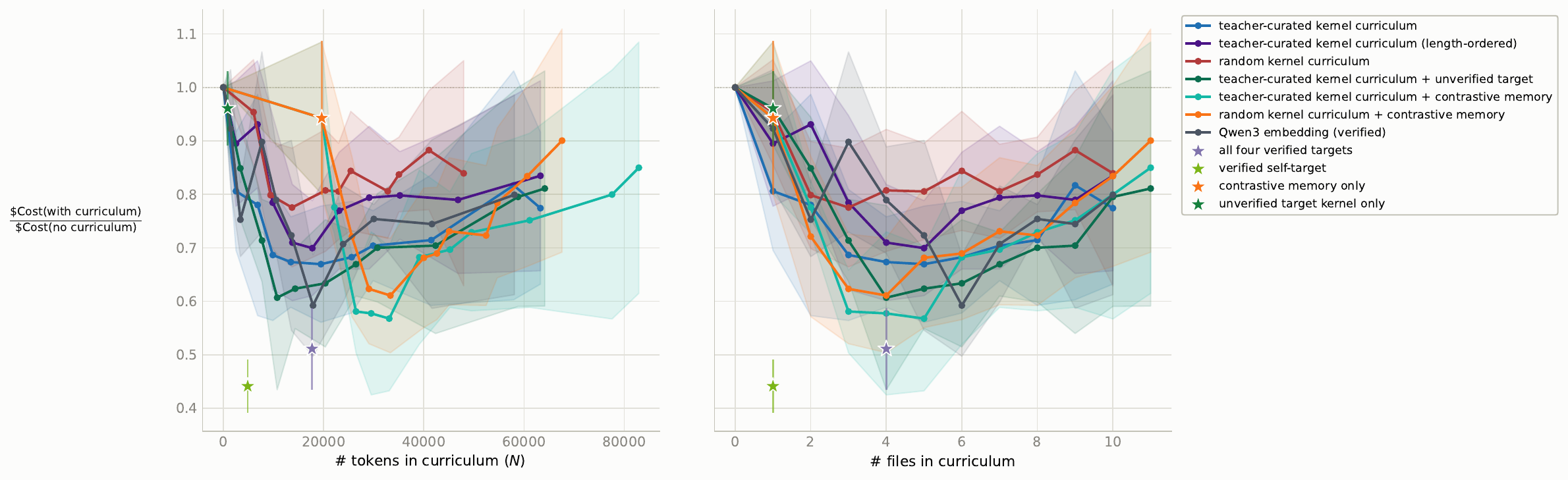}
\caption{\textbf{Normalized total cost across curriculum ablations.}
Panels report normalized total USD cost to first accepted solution, including
curriculum prefill and generation cost. The left panel uses total curriculum
tokens as the x-axis; the right panel uses the number of curriculum files.}
\label{fig:appendix-curriculum-cost-grid}
\end{figure}

This section reports the standard \opus{} runs, as opposed to the
time-optimized runs in the main text (i.e., where kernel speed is part of the
AutoHelix objective).
Figures~\ref{fig:app-opus-standard-scaling-curve}--\ref{fig:app-opus-standard-solve-rate-per-target}
give aggregate and per-target speedup, solve rate, and cost.
Figures~\ref{fig:app-opus-standard-proof-ablation-random}
and~\ref{fig:app-opus-standard-proof-ablation-teacher} ablate the content of
each curriculum example, removing proofs or kernel implementations while
keeping the selected kernels and their order fixed, and
Figures~\ref{fig:appendix-curriculum-ablation-grid}
and~\ref{fig:appendix-curriculum-cost-grid} compare speedup and cost across
all curriculum variants by curriculum tokens and by number of files.

\FloatBarrier

\subsection{Haiku Standard Results and Per-Task Breakdowns}
\label{app:haiku-standard-breakdowns}

\begin{figure}[!htbp]
\centering
\includegraphics[width=\linewidth]{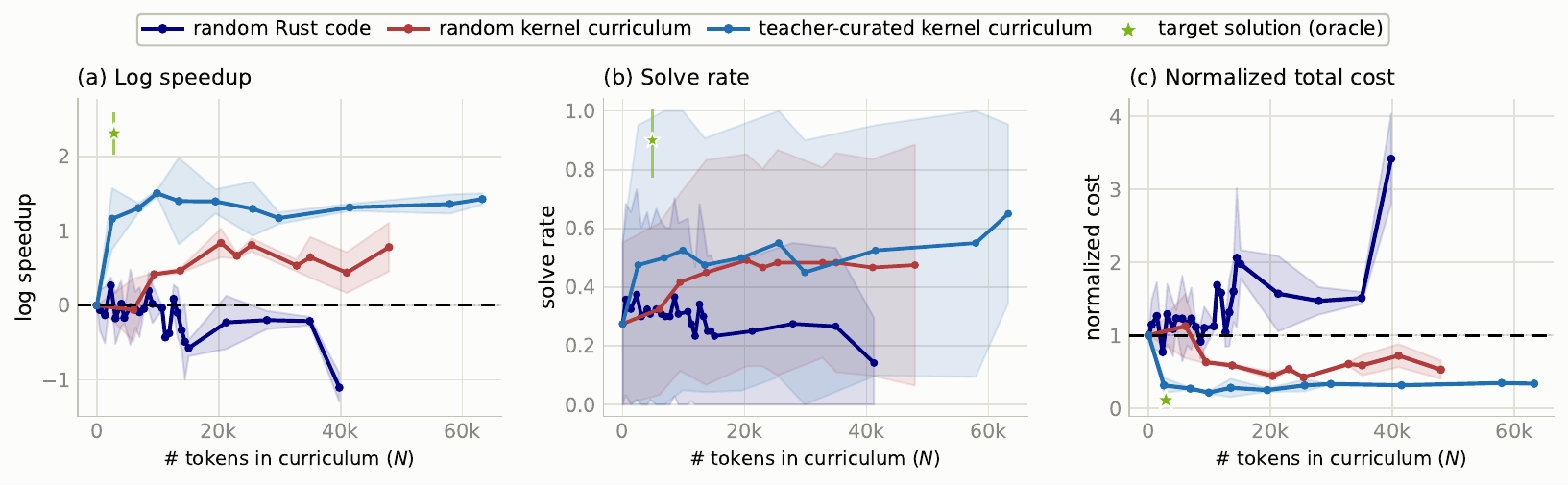}
\caption{\textbf{Haiku standard aggregate results.}
These are the earlier standard gated-only \haiku{} runs, using actual \haiku{}
curriculum tokens. \textit{(a)} Mean log speedup and \textit{(c)} total cost,
including curriculum prefill and generation, normalized by the no-curriculum
baseline; both use the two targets with a solved no-curriculum baseline
(\texttt{max}, \texttt{batchnorm2d}). \textit{(b)} Aggregate solve rate.}
\label{fig:app-haiku-standard-speedup-cost}
\label{fig:app-haiku-standard-solve-rate}
\end{figure}

\begin{figure}[!htbp]
\centering
\includegraphics[width=\linewidth]{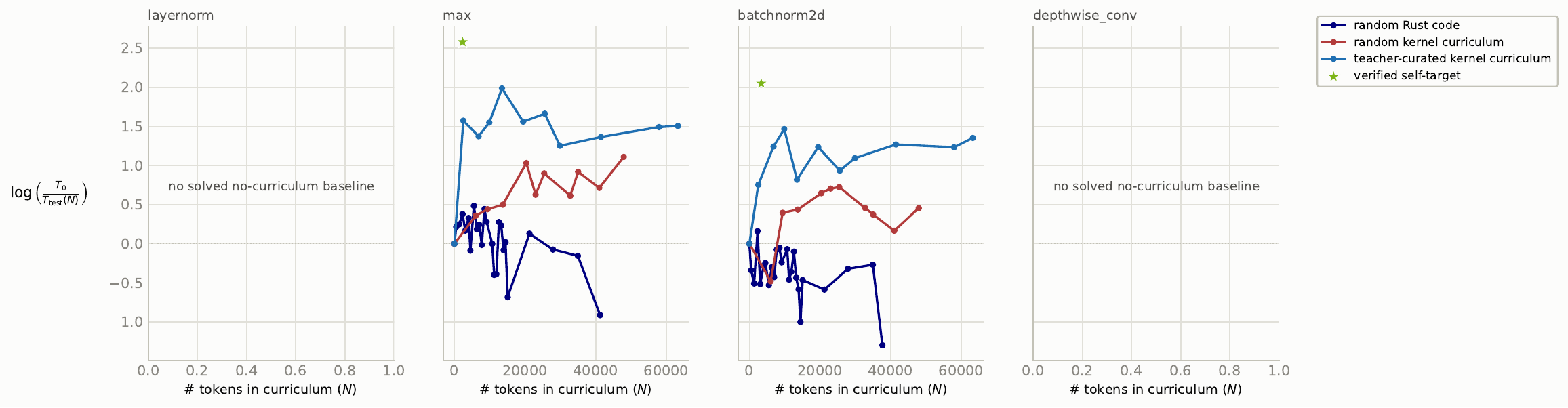}
\caption{\textbf{Per-target speedup for Haiku standard.}
Panels break down log speedup by held-out target, using actual Haiku
curriculum tokens on the x-axis.}
\label{fig:app-haiku-standard-speedup-per-target}
\end{figure}

\begin{figure}[!htbp]
\centering
\includegraphics[width=\linewidth]{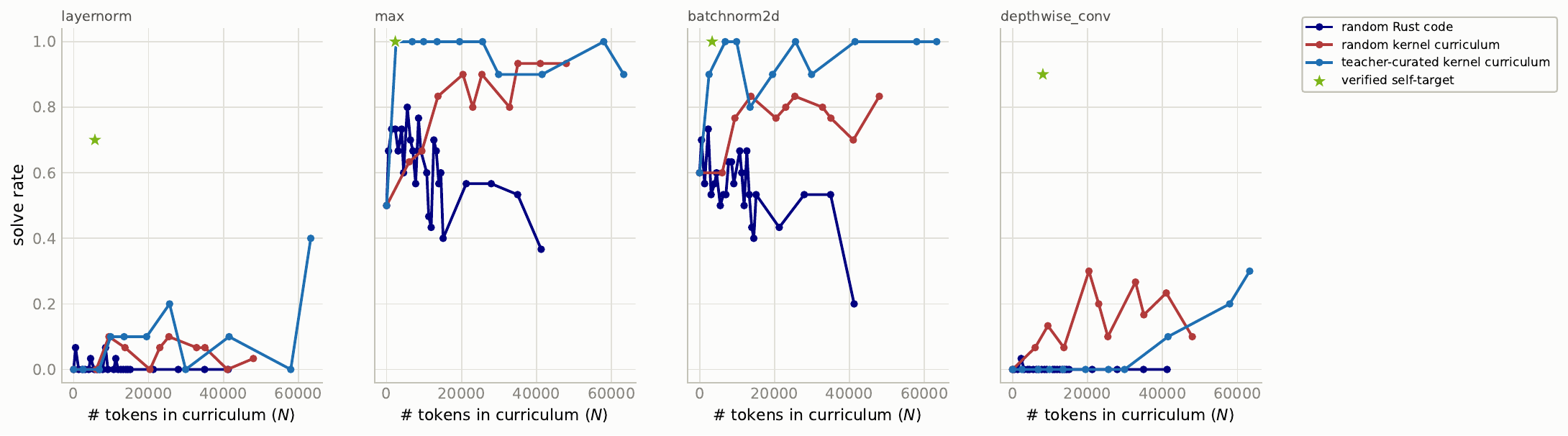}
\caption{\textbf{Per-target solve rate for Haiku standard.}
Panels break down solve rate by held-out target, using actual Haiku curriculum
tokens on the x-axis.}
\label{fig:app-haiku-standard-solve-rate-per-target}
\end{figure}

This section reports the standard \haiku{} runs, the counterpart to
Appendix~\ref{app:opus-standard-controls-ablations}, where correctness is the
only AutoHelix objective.
Figures~\ref{fig:app-haiku-standard-speedup-cost}--\ref{fig:app-haiku-standard-solve-rate-per-target}
give aggregate and per-target speedup, solve rate, and cost.

\section{Token Savings and Reasoning Topics}
\label{app:token-breakdown}

We examine where the output-token reduction occurs by comparing no curriculum
with the largest teacher-curated kernel curriculum
(\(k=10\), \(N=63{,}274\) tokens).
Figure~\ref{fig:token-breakdown} separates token accounting from an
annotation of the topics discussed in the agent's reasoning.
The accounting shows that reasoning tokens explain most of the output
reduction. The annotations associate most of the sampled reasoning reduction
with responses devoted primarily to proof development.

\paragraph{Trajectories and counting window.}
We use the \opus{} runs from the time-optimized experiment underlying
Figure~\ref{fig:opus-timeopt-speedup-cost}, with the same transcript prefix
ending at the first accepted solution.
Of the 80 recorded trajectories for these two conditions and four targets,
79 have complete accounting; one no-curriculum trajectory is excluded for
incomplete accounting.
All 79 retained trajectories reach an accepted solution, so their token
counts are observed expenditures and require no failure-cost imputation.
A trajectory contains multiple assistant responses and tool results.
We count each original response once, using its recorded output and
reasoning usage rather than tokenizing a rendered transcript.

\paragraph{Output accounting.}
For a response with output count \(o_m\) and known reasoning count \(r_m\),
we assign \(r_m\) to reasoning and classify the remaining \(o_m-r_m\)
tokens by the response's emitted blocks:
tool calls only, text only, or both tools and text.
The combined category is retained because a response-level usage counter
does not identify separate token counts for its text and tool arguments.
Output with an unknown reasoning split, unmatched main or auxiliary output,
and other residual output is retained as unresolved.
Tool results are inputs to subsequent requests and do not enter this
output partition.
For every retained trajectory, the five categories sum to its original
total output count. These assignments require no semantic annotation.

\paragraph{Reasoning-topic annotation.}
We use a frozen uniform sample of three eligible trajectories without
replacement from each target--condition cell (sampling seed \(20260928\)).
For the comparison in Figure~\ref{fig:token-breakdown}, this gives
24 trajectories containing 183 reasoning responses.
Each labeling request contains one response's complete returned reasoning
text, the preceding reasoning-text tail, and nearby tool-result and
tool-call excerpts.
The current text is divided losslessly into passages of at most 900
characters, with passage identifiers for evidence citations.
All passages from a response remain in one request and receive one
response-level annotation.
Condition, outcome, and token-count metadata are withheld, although the
text itself can reveal curriculum exposure.

An \opus{} labeler uses temperature zero, disabled thinking, and a
500-token annotation limit.
Its rubric distinguishes five topics:
\emph{proof development} establishes correctness through invariants,
specification equivalence, bounds, ghost state, or verifier tactics;
\emph{Rust implementation} expresses an approach through types, ownership,
operation wiring, and syntax;
\emph{algorithm strategy} chooses or changes the algorithm, tiling, fusion,
layout, or memory organization;
\emph{task understanding} interprets requirements, APIs, or contracts;
and \emph{workflow} manages files, tools, checks, or reporting without a
substantive proof, implementation, or design decision.
In particular, planning a correctness argument is labeled proof development.
The labeler records all substantive topics and a dominant topic, using
\emph{mixed} when several topics are comparable and \emph{unknown} when
the evidence is insufficient.
Schema and evidence-citation checks accept 178 of the 183 annotations;
the remaining five are retained as unknown.

\begin{algorithm}[!htbp]
\caption{Output accounting and reasoning-topic attribution}
\label{alg:token-breakdown}
\small
\begin{algorithmic}[1]
\REQUIRE Eligible trajectories \(\mathcal R_{j,k}\), for target \(j\) and
condition \(k\in\{0,10\}\); original usage counters and response records;
frozen three-trajectory samples \(\mathcal S_{j,k}\); topic rubric.
\ENSURE Accounting ratios \(A_{k,c}\) and topic-attribution ratios \(S_{k,a}\).
\FOR{each target \(j\) and condition \(k\)}
    \FOR{each trajectory \(\tau\in\mathcal R_{j,k}\)}
        \STATE Select the original responses in the counting window.
        \STATE Accumulate the five accounting categories in \(X_{\tau,c}\).
        \STATE Retain unresolved output and check \(\sum_c X_{\tau,c}=O_\tau\).
    \ENDFOR
    \STATE Compute the mean accounting count \(\bar X_{j,k,c}\) for each category \(c\).
    \FOR{each sampled trajectory \(\tau\in\mathcal S_{j,k}\)}
        \FOR{each reasoning response \(m\) in \(\tau\)}
            \STATE Form a packet from its complete visible text and nearby context.
            \STATE Obtain a dominant topic \(\ell_m\) and supporting passage identifiers.
            \STATE Map missing or invalid annotations to \(\mathrm{unknown}\).
            \STATE Assign the whole original reasoning count \(r_m\) to \(\ell_m\).
        \ENDFOR
        \STATE Sum assigned counts into \(Y_{\tau,a}\); check
        \(\sum_a Y_{\tau,a}=\sum_{m\in\tau}r_m\).
    \ENDFOR
    \STATE Set \(\bar Y_{j,k,a}=\frac{1}{3}\sum_{\tau\in\mathcal S_{j,k}}Y_{\tau,a}\).
\ENDFOR
\STATE For each target \(j\), set
\(B_j=\frac{1}{|\mathcal R_{j,0}|}\sum_{\tau\in\mathcal R_{j,0}}O_\tau\).
\STATE \textbf{return}\(A_{k,c}=\frac{1}{4}\sum_j\bar X_{j,k,c}/B_j\) and
\(S_{k,a}=\frac{1}{4}\sum_j\bar Y_{j,k,a}/B_j\).
\end{algorithmic}
\end{algorithm}

\paragraph{Token attribution and aggregation.}
Algorithm~\ref{alg:token-breakdown} assigns the original reasoning count of
a response to its dominant visible topic. Formally, for topic \(a\),
\begin{equation}
Y_{\tau,a}=\sum_{m\in\tau}r_m\,\mathbf{1}\{\ell_m=a\}.
\label{eq:topic-token-attribution}
\end{equation}
This counts neither the words in the returned reasoning text nor the
labeler's annotation tokens.
All 183 sampled responses have known reasoning counters, and the seven
topic categories reconcile with their \(2{,}706{,}123\) reasoning tokens.
Uniform sampling makes the three-trajectory mean an estimate of the
eligible mean within each target and condition.

Let \(B_j\) be target \(j\)'s mean no-curriculum total output, computed from
all its accounting-complete baseline trajectories.
We divide each target's accounting mean or topic estimate by its own
\(B_j\), then average the four ratios as specified in the algorithm.
Thus, the baseline accounting bar sums to one; the other bars retain the
same denominator and can be shorter.
The denominator is fixed across conditions for a given target.
This gives the four targets equal weight without allowing targets with
longer baseline trajectories to dominate the comparison.

\paragraph{Findings.}
Total output falls from \(1.000\) to \(0.374\), a \(62.6\%\) reduction
under this task-wise normalization.
Reasoning falls from \(0.869\) to \(0.287\), accounting for
\(93.0\%\) of the total output reduction.
In the semantic sample, proof-attributed reasoning falls from \(0.746\)
to \(0.160\).
This accounts for \(87.5\%\) of the sampled reasoning reduction, whose
total falls from \(0.871\) to \(0.202\).
The two savings shares use their respective full-accounting and sampled
denominators and are computed from unrounded values.
The measured reduction is therefore concentrated in reasoning-token
expenditure, and the response labels associate it primarily with developing
correctness arguments.

\paragraph{Interpretation of the topic labels.}
A response may develop a proof while also discussing Rust code or execution
strategy.
Assigning its entire reasoning budget to its dominant topic is a
response-level attribution, not a measurement of the tokens devoted to
each topic within that response.
A stricter rule that assigns every multi-topic response to mixed places
\(99.6\%\) of this sample's reasoning tokens in that category.
The dominant-topic analysis is consequently descriptive: it does not
identify an exact semantic partition of hidden reasoning or establish
which reasoning process caused the savings.
The label checks establish schema and citation validity, not independent
semantic accuracy.
The measured reasoning-token reduction does not depend on these labels.
\FloatBarrier

\section{Expanded Related Work}
\label{app:expanded-related-work}

\textbf{Agentic Kernel Optimization.} Accelerator-kernel generation has become
a common testbed for agentic code generation. KernelBench evaluates whether
language models can produce correct and faster GPU kernels from PyTorch
workloads, and later systems add structured execution loops around kernel
search~\citep{kernelbench}. CUDA Agent trains an
agentic RL system around protected compilation, numerical testing, and
profiling rewards; KernelAgent uses profiler-guided multi-agent optimization
for Triton kernels; and SOL-ExecBench scores generated kernels by distance to a
hardware speed-of-light estimate while documenting reward-hacking defenses for
execution-based
evaluation~\citep{cuda-agent,kernelagent-pytorch,sol-execbench}. Recursive's
automated-research report similarly treats GPU kernel optimization as one
instance of a broader loop that proposes ideas, runs experiments, validates
results, and carries forward useful context~\citep{recursive2026}. These works
primarily ask whether agents can find fast executable kernels under dynamic
checks and hardware measurements. Our question is different: we ask whether
memory helps an agent reach a proof-carrying \nki{}-style kernel
representation, where success is tied to a frozen functional contract rather
than to sampled input tests alone.

\textbf{Accelerator-Specific Search.} Work on emerging tensor accelerators is
especially close to our setting. AccelOpt studies self-improving agents for
AWS Trainium \nki{} kernels and introduces NKIBench, optimization memory,
profiling feedback, and beam search, but accepts kernels through randomized
CPU-reference tests and optimizes
percentage of peak throughput~\citep{accelopt}. Autocomp targets low-resource
tensor accelerators with structured optimization menus, hardware/simulation
feedback, and schedule reuse across similar operators, showing that reusable
optimization structure can reduce search cost under fixed sample
budgets~\citep{autocomp}. We share the view that domain structure and reusable
experience matter for accelerator code. The distinction is that we do not
optimize an already executable kernel toward a throughput target. We study the
generation of Rust/\verus{} \nki{}-style programs and proof artifacts,
including explicit memory movement, tile operations, and trusted primitive
specifications.

\textbf{Agent Memory.} ReasoningBank distills successful and failed
trajectories into reusable reasoning memories and shows that retrieved
memories can improve success rate and average interaction length on web and
software-engineering agents~\citep{reasoningbank2026}. AccelOpt's optimization
memory and Autocomp's
schedule reuse give analogous evidence inside systems-code search, while
Recursive's report frames long-run automated research as a process of retaining
useful experimental context and combining promising
branches~\citep{accelopt,autocomp,recursive2026}. These works motivate memory
as a search prior, but their memory mechanisms are used for web tasks,
software-engineering tasks, or performance optimization loops. Here, memory is
evaluated as a curriculum of verified kernel and proof examples for held-out
kernel-generation tasks. The measured outcome is not only whether the agent
succeeds, but how many output tokens it spends before reaching a verified
solution.

\textbf{Time and Scaling Laws.} Achille and Soatto model verifier-guided
agents as universal task solvers and argue that, when a checker or reward
function is available, learning should be measured by reduced time-to-solve
rather than only eventual success~\citep{achille-soatto-universal-task-solvers}.
Their framework links search speed-up to algorithmic mutual information between
prior data and successful solution trajectories, and derives Hilberg-style time
and memory scaling laws under assumptions about reusable long-tail structure.
This theory motivates our use of output tokens as the search-cost metric. Our
contribution is a concrete empirical setting with held-out
Trainium/\nki{}-style Rust/\verus{} kernels, finite curricula of verified
examples, and acceptance checks over generated code and proof artifacts rather
than universal-solver bounds alone.

\textbf{Verifier-Guided Code Generation.} SAFE uses verifier-filtered
self-evolution and self-debugging data to improve automated proof generation
for Rust/\verus{} programs, and AlgoVeri evaluates verified code generation
across Dafny, \verus{}, and Lean, highlighting both
the strength of verifier feedback and the difficulty of producing proofs that
also match the intended algorithm~\citep{safe-verus,algoveri}. AutoHelix-style
verified iteration supplies the loop pattern we build on~\citep{autohelix2026}.
The cited verified-code work focuses on ordinary algorithms or proof-data
bootstrapping. It does not study accelerator-kernel structure, nor does it ask
how example memory changes the cost of verifier-guided search. Our setting sits
between agentic kernel optimization and verified program synthesis. The agent
must produce code that looks like a kernel, proves the intended tensor
semantics, and passes additional checks that reject proof escape hatches or
scalar implementations that satisfy the theorem while missing the intended
\nki{} structure.

\section{Representative Train-Pool Kernel Files}
\label{app:train-kernel-examples}

Below we provide two representative train-pool kernel files, \texttt{sum} and \texttt{rmsnorm}, as they appear in curricula.

\definecolor{trainkernelbg}{HTML}{F5F6F7}
\definecolor{trainkernelborder}{HTML}{D4D8DD}
\definecolor{trainkerneltext}{HTML}{252A31}
\definecolor{trainkernelnumber}{HTML}{858C96}
\definecolor{trainkernelkeyword}{HTML}{145AA3}
\definecolor{trainkernelproof}{HTML}{7546A8}
\definecolor{trainkerneltype}{HTML}{9A5418}
\definecolor{trainkernelcomment}{HTML}{39734D}
\definecolor{trainkernelstring}{HTML}{A33B36}

\lstdefinelanguage{RustVerus}{
    sensitive=true,
    morekeywords={
        as, async, await, break, const, continue, crate, dyn, else, enum,
        extern, false, fn, for, if, impl, in, let, loop, match, mod, move,
        mut, pub, ref, return, self, Self, static, struct, super, trait,
        true, type, unsafe, use, where, while
    },
    morekeywords=[2]{
        assert, assume, by, decreases, ensures, exists, forall, ghost,
        implies, invariant, proof, recommends, requires, spec, tracked,
        verus
    },
    morekeywords=[3]{
        bool, f32, f64, i8, i16, i32, i64, i128, isize, nat, int,
        u8, u16, u32, u64, u128, usize, Rect, Seq, Tensor, Tile
    },
    morecomment=[l]{//},
    morecomment=[s]{/*}{*/},
    morestring=[b]",
    morestring=[b]'
}

\lstdefinestyle{trainkernel}{
    language=RustVerus,
    basicstyle=\ttfamily\scriptsize,
    identifierstyle=\color{trainkerneltext},
    keywordstyle=\color{trainkernelkeyword},
    keywordstyle=[2]\color{trainkernelproof},
    keywordstyle=[3]\color{trainkerneltype},
    commentstyle=\color{trainkernelcomment},
    stringstyle=\color{trainkernelstring},
    backgroundcolor=\color{trainkernelbg},
    frame=single,
    framerule=0.4pt,
    rulecolor=\color{trainkernelborder},
    framesep=5pt,
    numbers=left,
    numberstyle=\ttfamily\tiny\color{trainkernelnumber},
    numbersep=8pt,
    xleftmargin=2.25em,
    framexleftmargin=1.8em,
    framexrightmargin=0.4em,
    breaklines=true,
    breakatwhitespace=false,
    columns=fullflexible,
    keepspaces=true,
    showstringspaces=false,
    extendedchars=true,
    tabsize=4,
    aboveskip=0.75em,
    belowskip=0.75em,
    literate=
        {§}{{\S}}1
        {²}{{\textsuperscript{2}}}1
        {·}{{$\cdot$}}1
        {×}{{$\times$}}1
        {Σ}{{$\Sigma$}}1
        {∈}{{$\in$}}1
        {≤}{{$\leq$}}1
        {—}{{\textemdash}}1
}

\subsection{sum}
\begin{lstlisting}[style=trainkernel]
#![cfg_attr(verus_keep_ghost, verifier::loop_isolation(false))]
#![allow(non_snake_case)]

use vstd::prelude::*;
use crate::tensor::Tensor;
use crate::rect::Rect;
use crate::tile_size::PMAX;
use crate::ops::isa::dma::{dma_copy_load, dma_copy_store};
use crate::ops::isa::vector_engine::tensor_reduce_sum_axis1;
#[cfg(verus_keep_ghost)]
use crate::spec::row_sum;
#[cfg(verus_keep_ghost)]
use crate::lemmas::lemma_tile_row_is_row_sum;

verus! {

pub fn sum(
    x: &Tensor,
    out: &mut Tensor,
)
    requires
        x.wf(), old(out).wf(),
        old(out).rows_spec() == x.rows_spec(), old(out).cols_spec() == 1,
        x.rows_spec() % (PMAX as int) == 0,
    ensures
        final(out).wf(),
        final(out).rows_spec() == x.rows_spec(), final(out).cols_spec() == 1,
        forall|i: int|
            0 <= i < x.rows_spec() ==>
                #[trigger] final(out).idx(i, 0) == row_sum(x, i, x.cols_spec() as int),
{
    let rows = x.rows();
    let cols = x.cols();
    let m_tiles: usize = rows / PMAX;
    let mut k: usize = 0;
    while k < m_tiles
        invariant
            out.wf(),
            out.rows_spec() == rows, out.cols_spec() == 1,
            forall|i: int|
                0 <= i < k * PMAX ==>
                    #[trigger] out.idx(i, 0) == row_sum(x, i, cols as int),
        decreases m_tiles - k,
    {
        let r0 = k * PMAX;
        let rect = Rect::new(r0, 0, PMAX, cols);
        let x_tile = dma_copy_load(x, rect);           // [PMAX, cols]
        let col = tensor_reduce_sum_axis1(&x_tile);    // [PMAX, 1], col.idx(ii,0) == sum_axis1_row(x_tile, ii)
        let out_rect = Rect::new(r0, 0, PMAX, 1);
        dma_copy_store(out, out_rect, &col);

        proof {
            assert forall|i: int| 0 <= i < (k + 1) * PMAX
                implies #[trigger] out.idx(i, 0) == row_sum(x, i, cols as int)
            by {
                if i >= r0 as int {
                    lemma_tile_row_is_row_sum(&x_tile, x, i - r0 as int, i, cols as int);
                }
            }
        }
        k += 1;
    }
}

} // verus!
\end{lstlisting}

\subsection{rmsnorm}
\begin{lstlisting}[style=trainkernel]
#![cfg_attr(verus_keep_ghost, verifier::loop_isolation(false))]
#![allow(non_snake_case)]

use vstd::prelude::*;
use crate::tensor::Tensor;
use crate::tile::Tile;
use crate::rect::Rect;
use crate::tile_size::PMAX;
use crate::scalar::{ActFn, Scalar};
#[cfg(verus_keep_ghost)]
use crate::scalar::{sqrt_real, group_sqrt_axioms};
use crate::ops::isa::dma::{dma_copy_load, dma_copy_store};
use crate::ops::isa::scalar_engine::{activation, reciprocal, memset};
use crate::ops::isa::vector_engine::{tensor_tensor_mul, tensor_reduce_sum_axis1,
                                     tensor_scalar_add, tensor_scalar_mul};
#[cfg(verus_keep_ghost)]
use crate::spec::{sum_row, tile_row_slice, lemma_sum_row_push};

verus! {

// Σ_{j<len} x[i,j]²  (frozen theorem vocabulary, matches the rmsnorm task).
pub open spec fn row_sum_sq(x: &Tensor, i: int, len: int) -> real
    decreases len
{
    if len <= 0 { 0 as real }
    else { row_sum_sq(x, i, len - 1) + x.idx(i, len - 1) * x.idx(i, len - 1) }
}

// Mean square over the row.
pub open spec fn row_ms(x: &Tensor, i: int, len: int) -> real {
    row_sum_sq(x, i, len) / (len as real)
}

// Bridge: the sum over a squared tile row `ti` equals row_sum_sq of tensor row
// `xi`, when the tile cells at row `ti` equal x[xi,k]·x[xi,k]. Induction on len.
// Separate tile-row (`ti`) and tensor-row (`xi`) indices so the same bridge
// applies per band: the band-local row `ii` maps to absolute tensor row r0+ii.
proof fn lemma_sumsq_is_row_sum_sq(sq: &Tile, x: &Tensor, ti: int, xi: int, len: int)
    requires
        0 <= ti < sq.rows, 0 <= len <= sq.cols,
        forall|k: int| 0 <= k < sq.cols ==> #[trigger] sq.idx(ti, k) == x.idx(xi, k) * x.idx(xi, k),
    ensures
        sum_row(tile_row_slice(sq, ti, 0, len)) == row_sum_sq(x, xi, len),
    decreases len,
{
    if len <= 0 {
    } else {
        lemma_sumsq_is_row_sum_sq(sq, x, ti, xi, len - 1);
        lemma_sum_row_push(tile_row_slice(sq, ti, 0, len - 1), sq.idx(ti, len - 1));
    }
}

pub fn rmsnorm(
    x: &Tensor,
    eps: Scalar,
    n_recip: Scalar,       // 1/cols (n_recip * cols == 1)
    out: &mut Tensor,
)
    requires
        x.wf(), old(out).wf(),
        old(out).rows_spec() == x.rows_spec(), old(out).cols_spec() == x.cols_spec(),
        x.rows_spec() % (PMAX as int) == 0,
        eps.v() >= 0 as real,
        n_recip.v() * (x.cols_spec() as real) == 1 as real,
        // Non-degenerate row: sqrt input strictly positive.
        forall|i: int| 0 <= i < x.rows_spec() ==> #[trigger] row_ms(x, i, x.cols_spec() as int) + eps.v() > 0 as real,
    ensures
        final(out).wf(),
        final(out).rows_spec() == x.rows_spec(), final(out).cols_spec() == x.cols_spec(),
        forall|i: int, j: int|
            0 <= i < x.rows_spec() && 0 <= j < x.cols_spec() ==>
                #[trigger] final(out).idx(i, j)
                    == x.idx(i, j) / sqrt_real(row_ms(x, i, x.cols_spec() as int) + eps.v()),
{
    let rows = x.rows();
    let cols = x.cols();
    let m_tiles: usize = rows / PMAX;
    let mut k: usize = 0;
    while k < m_tiles
        invariant
            out.wf(),
            out.rows_spec() == rows, out.cols_spec() == cols,
            forall|i: int, j: int|
                0 <= i < k * PMAX && 0 <= j < cols ==>
                    #[trigger] out.idx(i, j)
                        == x.idx(i, j) / sqrt_real(row_ms(x, i, cols as int) + eps.v()),
        decreases m_tiles - k,
    {
        let r0 = k * PMAX;
        let rect = Rect::new(r0, 0, PMAX, cols);
        let x_tile = dma_copy_load(x, rect);                           // [PMAX, cols] band
        let sq_tile = tensor_tensor_mul(&x_tile, &x_tile);            // x²
        let sumsq_col = tensor_reduce_sum_axis1(&sq_tile);            // Σx²  [PMAX,1]
        let recipN_col = memset(PMAX, 1, n_recip);           // 1/cols  [PMAX,1]
        let ms_col = tensor_scalar_mul(&sumsq_col, &recipN_col);      // row_ms = Σx²/cols
        let eps_col = memset(PMAX, 1, eps);                   // eps  [PMAX,1]
        let var_col = tensor_scalar_add(&ms_col, &eps_col);          // row_ms + eps

        proof {
            broadcast use group_sqrt_axioms;
            // var_col.idx(ii,0) == row_ms + eps > 0 (precondition), so sqrt/reciprocal safe.
            assert forall|ii: int| 0 <= ii < PMAX implies #[trigger] var_col.idx(ii, 0) > 0 as real by {
                lemma_sumsq_is_row_sum_sq(&sq_tile, x, ii, r0 as int + ii, cols as int);
                let xi = r0 as int + ii;
                let ss = row_sum_sq(x, xi, cols as int);
                let r = n_recip.v();
                assert(ss * r == ss / (cols as real)) by (nonlinear_arith)
                    requires r * (cols as real) == 1 as real, cols >= 1;
                assert(var_col.idx(ii, 0) == row_ms(x, xi, cols as int) + eps.v());
            }
        }

        let one = Scalar::one();
        let zero = Scalar::zero();
        let rms_col = activation(&var_col, ActFn::Sqrt, one, zero);  // sqrt(row_ms+eps)  [PMAX,1]
        let recip_col = reciprocal(&rms_col);                        // 1/rms, recip·rms==1
        let out_tile = tensor_scalar_mul(&x_tile, &recip_col);       // x · (1/rms)
        let ghost out_pre = *out;
        dma_copy_store(out, rect, &out_tile);

        proof {
            broadcast use group_sqrt_axioms;
            assert forall|i: int, j: int|
                0 <= i < (k + 1) * PMAX && 0 <= j < cols
                implies #[trigger] out.idx(i, j)
                    == x.idx(i, j) / sqrt_real(row_ms(x, i, cols as int) + eps.v())
            by {
                if i < r0 as int {
                    assert(out.idx(i, j) == out_pre.idx(i, j));
                } else {
                    let ii = i - r0 as int;
                    lemma_sumsq_is_row_sum_sq(&sq_tile, x, ii, i, cols as int);
                    let ss = row_sum_sq(x, i, cols as int);
                    let r = n_recip.v();
                    assert(ss * r == ss / (cols as real)) by (nonlinear_arith)
                        requires r * (cols as real) == 1 as real, cols >= 1;
                    assert(var_col.idx(ii, 0) == row_ms(x, i, cols as int) + eps.v());
                    let vv = row_ms(x, i, cols as int) + eps.v();      // var_col.idx(ii,0), > 0
                    let s = sqrt_real(vv);                             // rms_col.idx(ii,0)
                    let rc = recip_col.idx(ii, 0);                    // 1/s: rc * s == 1
                    let xv = x.idx(i, j);
                    // Goal: xv * rc == xv / s. Since rc*s==1, rc == 1/s, so xv*rc == xv/s.
                    assert(s != 0 as real) by {
                        assert(sqrt_real(vv) * sqrt_real(vv) == vv);
                        assert(s != 0 as real) by (nonlinear_arith)
                            requires s * s == vv, vv > 0 as real;
                    }
                    assert(xv * rc == xv / s) by (nonlinear_arith)
                        requires rc * s == 1 as real, s != 0 as real;
                }
            }
        }
        k += 1;
    }
}

} // verus!
\end{lstlisting}

\end{document}